\RequirePackage{fix-cm}
\documentclass[10pt,twocolumn,letterpaper]{article}
\usepackage[pagenumbers]{cvpr}

\usepackage{tabularx,array,multirow,float,placeins}
\usepackage{microtype}
\usepackage[hidelinks,breaklinks,bookmarksnumbered]{hyperref}
\def\confName{CVPR}
\def\confYear{2027}
\newif\ifmarkchanges
\markchangesfalse
\ifmarkchanges
  \definecolor{Revision}{RGB}{0,68,178}
\else
  \colorlet{Revision}{black}
\fi
\DeclareRobustCommand{\rev}[1]{{\color{Revision}#1}}
\DeclareCaptionFont{revision}{\color{Revision}}
\newcommand{\newfloatstyle}{\color{Revision}\captionsetup{font={small,revision}}}
\newenvironment{addedtext}{\par\begingroup\color{Revision}}{\par\endgroup}
\title{Vision-Grounded Metric Primitives for Precise and Compositional Robotic Manipulation}
\author{%
  \rev{Zhongben Gong\textsuperscript{1}, Zicheng Huang\textsuperscript{1}, Kangwen Sun\textsuperscript{1},
  Xiaoqun Wu\textsuperscript{1}, Mingyang Zhou\textsuperscript{1}, Hui Huang\textsuperscript{1}}\\
  \rev{\normalsize\textsuperscript{1}College of Computer Science \& Software Engineering, Shenzhen University (szu.edu.cn) - CN}%
}
\hypersetup{pdftitle={Vision-Grounded Metric Primitives for Precise and Compositional Robotic Manipulation},pdfauthor={Zhongben Gong, Zicheng Huang, Kangwen Sun, Xiaoqun Wu, Mingyang Zhou, Hui Huang}}
\begin{document}
\maketitle

\begin{abstract}
	Robotic manipulation requires both flexible instruction
	understanding and precise geometric execution, from numerical
	placement constraints and object-attribute comparisons to ordered
	multi-step operations. Despite advances in vision-language-action
	(VLA) models, satisfying explicit metric and compositional
	constraints remains challenging. We introduce \textbf{VGMP}
	(\emph{Vision-Grounded Metric Primitives}), a framework for
	closed-loop manipulation that reconstructs object-centric geometry
	from calibrated multi-view RGB-D observations using visual semantic
	priors and instance segmentation. Each primitive records object
	geometry, supporting visual evidence, and associations across
	observations. A language model uses this representation to plan
	actions, which VGMP checks against geometric constraints before
	execution. We introduce \emph{MetricComp-Bench}, a six-family
	benchmark for manipulation under geometric and compositional
	distribution shifts. Across 218 simulated conditions, VGMP achieves
	\textbf{83.9\%} strict physical success, compared with 61.9\% for
	the same language model planning from annotated images and
	\textbf{50.9\%} for the strongest of four fully fine-tuned
	$\pi_{0.5}$ baselines. Metric inputs also yield higher success when
	the model generates policy programs (62.4\% vs.\ 40.8\%). In
	several settings, VLA policies perform better with visually marked
	targets than with numerical instructions. We further evaluate VGMP
	on language-constrained packing in RealPack, multi-layer packing in
	PackLab-Bench, and real-world manipulation with an xArm7 robot.
\end{abstract}

\section{Introduction}
\label{sec:introduction}

Robotic manipulation requires both precise geometric
execution and flexible task understanding. A robot may
be instructed to select an object by its dimensions,
place it entirely within a designated region, or
temporarily relocate an object before grasping it again.
Such tasks involve more than accurate positioning:
the robot must interpret natural-language constraints,
select and sequence appropriate operations, and update
its decisions as the scene changes. Adapting to new
combinations of object attributes, spatial relationships,
and operation sequences further requires compositional
reasoning grounded in the current environment.

\begin{figure}[t]
	\centering
	\includegraphics[width=\columnwidth]
	{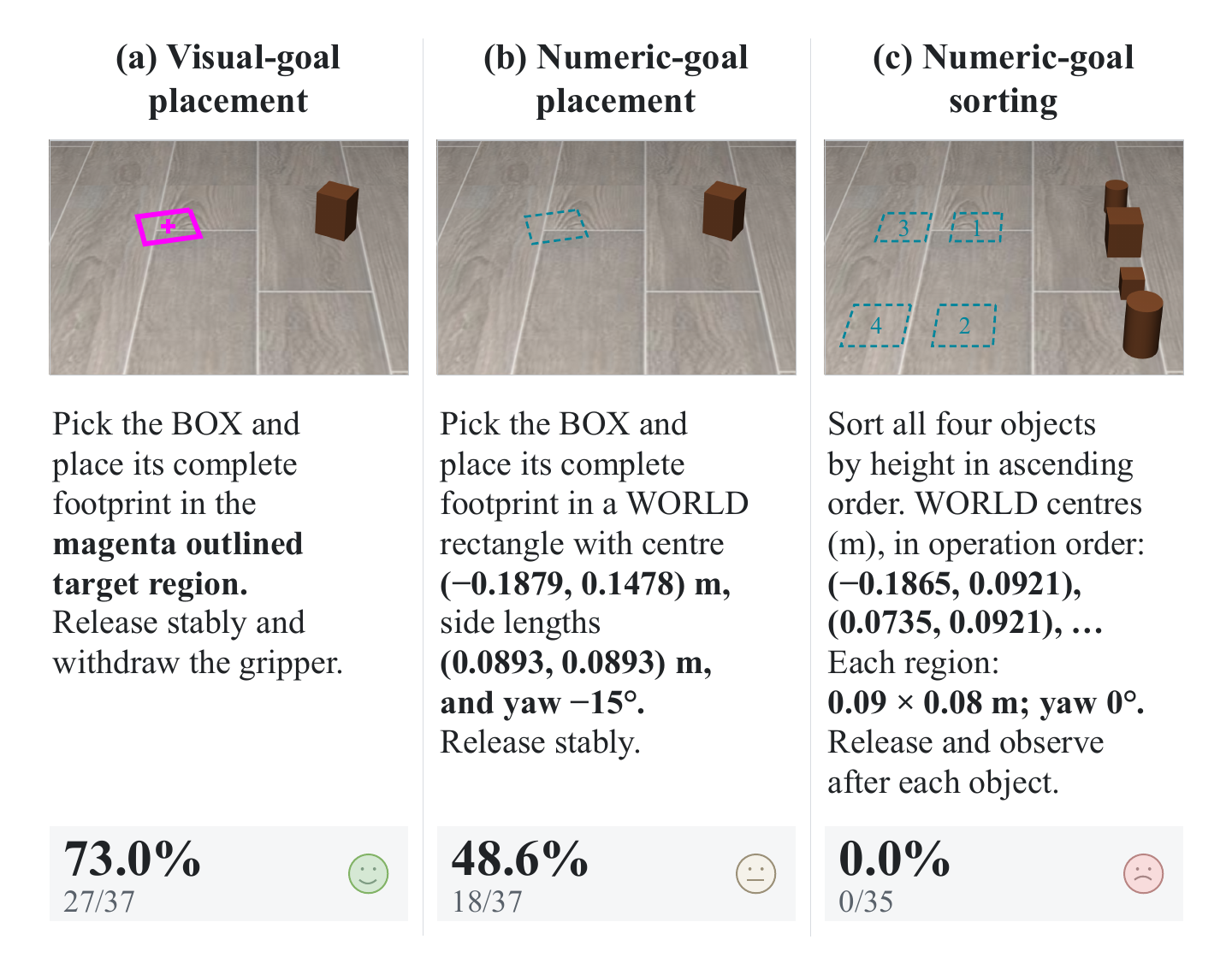}
	\caption{
		Three representative manipulation tasks from our
		state-conditioned $\pi_{0.5}$ evaluations, showing
		initial scenes, abbreviated language instructions,
		and task-family strict success rates.
		(a,b) Placement tasks specify the same
		target using a visual cue or numerical world coordinates.
		(c) Sorting task requires four height-ordered placements into
		numerical targets.
		The magenta outline reproduces the cue provided to
		the policy, while the cyan dashed outlines visualize
		numerical targets and are absent from the actual
		model inputs. Images are high-resolution renderings
		of recorded initial states.
	}
	\label{fig:motivation}
\end{figure}

Classical geometric manipulation and task-and-motion
planning provide powerful tools for constrained motion
and multi-step execution~\cite{garrett2021tamp}, commonly
operating on structured object states, task goals, and
action models. Vision-language-action (VLA) models offer
a complementary paradigm, learning flexible
language-conditioned behaviors from visual and robotic
data~\cite{zitkovich2023rt2,kim2024openvla,
	black2024pi0,physicalintelligence2025pi05}.
However, learned action prediction does not inherently
provide explicit metric computation or geometric validity
checks. Figure~\ref{fig:motivation} illustrates these challenges
in our $\pi_{0.5}$ evaluations, spanning visually
specified placement, numerical placement constraints,
and height-ordered multi-object sorting.
 Language-model-based
approaches further enable instruction interpretation,
programmatic reasoning, and flexible skill composition
~\cite{liang2023codeaspolicies,huang2023voxposer}.
Together, these developments motivate an actionable
geometric representation that connects language-level
decisions, current visual measurements, and physically
constrained execution.

This combination of flexible planning and geometric
precision is particularly relevant to structured
manipulation settings where objects admit compact
metric descriptions. Examples include robotic packing
of box-shaped products~\cite{shome2019packing},
rearranging test tubes in racks~\cite{wan2022testtubes},
and handling sample vials in automated laboratories
~\cite{butterworth2023vialhandling}.
In these settings, a small set of geometric parameters
can support attribute comparisons, spatial constraint
checking, and sequential manipulation. Our study
focuses on upright rigid objects represented by simple
geometric primitives, providing a controlled setting
for investigating these capabilities.

We introduce \textbf{VGMP} (\emph{Vision-Grounded Metric
	Primitives}), a framework that connects visual observations
to geometric reasoning and robotic manipulation. VGMP
reconstructs metric object primitives from calibrated
multi-view RGB-D observations, guided by qualitative
visual priors and SAM 3 segmentation~\cite{carion2025sam3}.
Each primitive exposes measurable geometry, observation
evidence, and temporal associations to a language-model
planner. The planner selects objects, targets, and
manipulation skills, while geometric action admission
checks proposed operations against spatial and operational
constraints. Feedback-controlled execution and subsequent
visual observations maintain an updated geometric scene
throughout multi-step manipulation.

To evaluate these capabilities, we construct
\emph{MetricComp-Bench} (\emph{Metric and Compositional
	Manipulation Benchmark}), a compact, purpose-built
diagnostic benchmark based on LIBERO~\cite{liu2023libero}.
It comprises six task families spanning metric placement,
attribute selection, reference-relative positioning,
stacking, ordered sorting, and regrasping, with controlled
geometric and compositional distribution shifts.
Success is evaluated through complete physical operation
histories, including geometric validity, stable release,
and correct operation sequences. \rev{To assess whether access to
object measurements helps planning, we compare metric
primitives with annotated camera views under two decision
interfaces. The same language model selects each action
directly or generates a policy program following Code as
Policies~\cite{liang2023codeaspolicies}.}
Across 218 registered
simulated task conditions, VGMP achieves
\textbf{183/218 (83.9\%)} strict physical success,
compared with \textbf{111/218 (50.9\%)} for the strongest
of four fully fine-tuned $\pi_{0.5}$ variants evaluated
with different goal presentations and proprioceptive
conditioning settings.
\rev{With metric inputs, strict success exceeds that with
annotated images by 22.0 percentage points for stepwise
planning and 21.6 points for generated programs. We further study how metric planning transfers
to language-constrained inventory rearrangement in
RealPack and multi-layer packing in
PackLab-Bench~\cite{zhou2026packlab}.}

\noindent\textbf{Our contributions are threefold:}
\begin{itemize}
	\item An actionable vision-grounded metric primitive
	representation that couples finite object geometry
	with observation evidence and operation-specific
	qualifications.
	
	\item VGMP, a closed-loop framework connecting
	metric geometric reasoning, language-model planning,
	explicit action admission, and feedback-controlled
	robot execution.
	
	\item MetricComp-Bench, a diagnostic evaluation of
	precise and compositional manipulation with strict
	physical-history scoring, together with a systematic
	comparison against fine-tuned $\pi_{0.5}$ policies
	under different goal and state conditioning settings.
\end{itemize}

\section{Related Work}
\label{sec:related_work}

\noindent\textbf{Spatial representations for manipulation.}
Explicit spatial representations connect visual observations to geometric decisions. PerAct~\cite{shridhar2023peract} encodes RGB-D observations in 3D voxels, RoboPoint~\cite{yuan2025robopoint} predicts language-conditioned spatial affordance points, and ReKep~\cite{huang2025rekep} formulates manipulation through relational keypoint constraints. OmniManip~\cite{pan2025omnimanip} uses object-centric interaction primitives to express 3D spatial constraints. Our approach uses vision-grounded metric shape primitives to expose finite object extents, measurable attributes, and temporal identity for geometric reasoning and manipulation.

\noindent\textbf{Vision-language planning and geometric reasoning.}
Code as Policies~\cite{liang2023codeaspolicies}
generates executable programs that compose perception,
geometric computation, and robot control APIs.
Inner Monologue~\cite{huang2023innermonologue}
incorporates environmental feedback into language-model
planning, while VoxPoser~\cite{huang2023voxposer}
constructs 3D value maps for language-guided manipulation.
In contrast, VGMP centers planning and execution on an
evolving object-centric metric representation that combines
finite object geometry, observation evidence, operational
qualifications, and temporal associations.
This shared representation supports explicit geometric
action validation and history-aware planning across
successive manipulations.

\noindent\textbf{Learned vision-language-action policies.}
OpenVLA~\cite{kim2024openvla} and the $\pi_0$/$\pi_{0.5}$ family~\cite{black2024pi0,physicalintelligence2025pi05} learn language-conditioned robotic actions from visual observations and robot demonstrations. Visual-prompt approaches such as CrayonRobo~\cite{li2025crayonrobo} encode contact and movement cues directly in images. 
Alongside VGMP, we evaluate four fully fine-tuned
$\pi_{0.5}$ policies spanning numerical and mixed
visual-goal presentations, with and without
proprioceptive state conditioning, under a common
strict physical evaluation protocol.

\section{Method}
\label{sec:method}

\begin{figure*}[t]
	\centering
	\includegraphics[width=\textwidth]{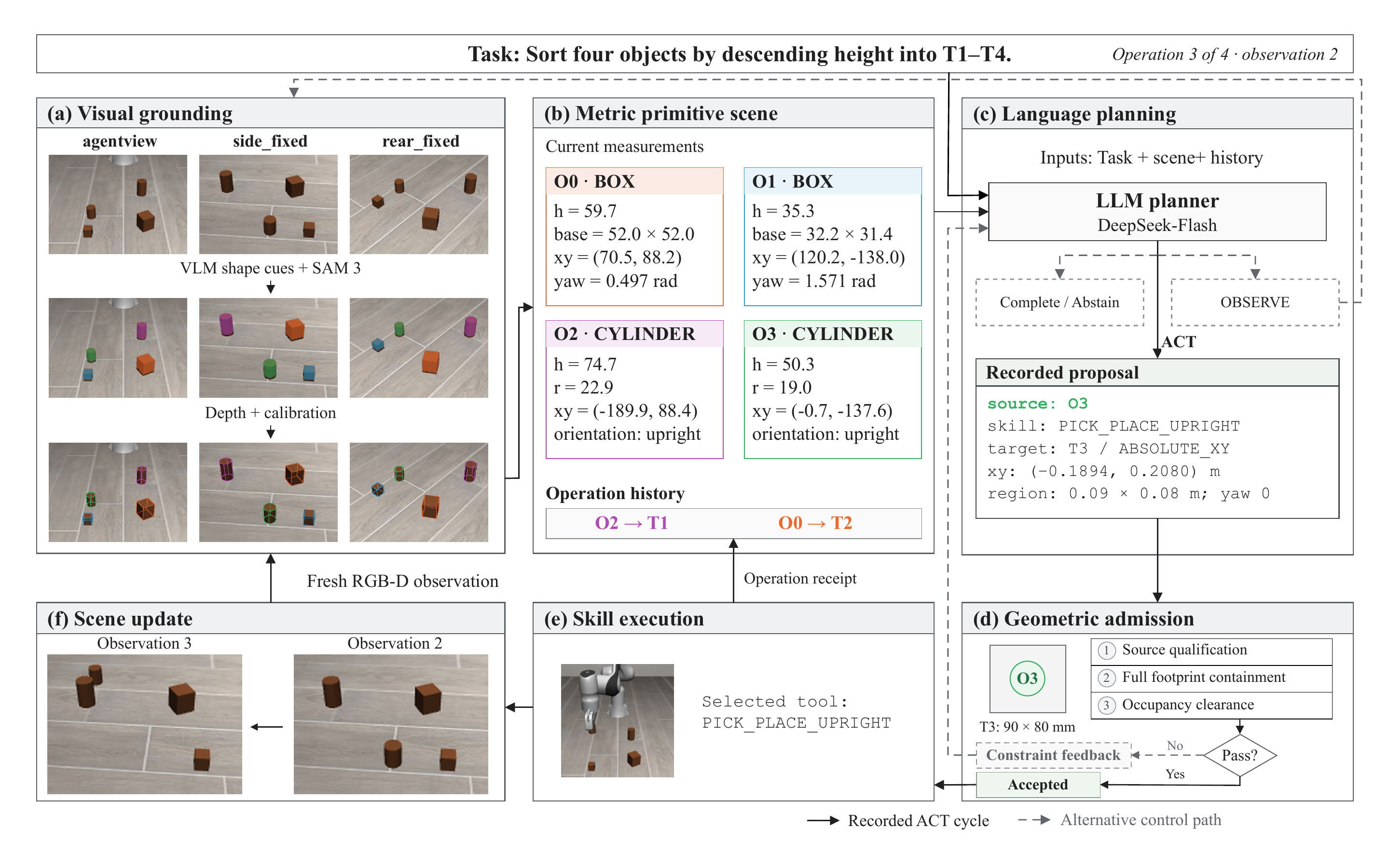}
	\caption{
		Overview of our framework, illustrated by a recorded
		height-sorting episode. Multi-view RGB-D observations
		are converted into metric primitives, which the language
		planner combines with the instruction and operation
		history to propose the next manipulation. Geometric
		admission checks the proposal before execution; fresh
		observations and delivery records support subsequent
		decisions. The illustrated cycle precedes the third
		of four placements. Object labels $O_0$--$O_3$ and
		target labels $T_1$--$T_4$ are abbreviated for display.
	}
	\label{fig:system_overview}
\end{figure*}

\subsection{Overview and Problem Formulation}
\label{sec:method_overview}

VGMP takes a natural-language instruction $L$,
calibrated multi-view RGB-D observations $\mathcal{O}_t$,
and robot proprioception $x_t$ to execute manipulation
operations satisfying geometric and sequential task
requirements. At each observation cycle $t$, visual
reconstruction produces an object-centric primitive scene:

\begin{equation}
	\mathcal{P}_t = \{P_i^t\}_{i=1}^{N_t},
	\label{eq:primitive_scene}
\end{equation}
where each primitive summarizes an object's metric geometry
and the evidence supporting its use in manipulation.
The operation history $\mathcal{H}_t$ records previously
delivered operations, including their source objects,
targets, and execution status.

As illustrated in Fig.~\ref{fig:system_overview}, the planner
uses the current scene and operation history to select the
next manipulation. Its structured proposal is checked by a
geometric admission module and executed through a selected
robot skill, with proprioception providing control feedback.
A new observation updates the scene, while the execution
record extends the history. Together, these inputs connect
the current geometry to the preceding operations throughout
the task.

\subsection{Vision-Grounded Metric Primitive Reconstruction}
\label{sec:primitive_reconstruction}

Recovering object geometry from images requires both semantic
identification and metric surface measurements. We combine
visual-language understanding with text-prompted segmentation
to locate candidate objects across calibrated RGB-D views.
A vision-language model first proposes a qualitative scene
inventory of shape categories, counts, and visually supported
structural assumptions. Shape descriptions provide prompts
for SAM 3~\cite{carion2025sam3}, which generates masks
independently in each view. The masks select depth pixels
corresponding to candidate object surfaces, linking the
semantic inventory to measured geometric evidence.

These surface observations are brought into a common world
frame through calibrated depth unprojection. For pixel
$(u,v)$ with depth $d$, camera intrinsics $\mathbf{K}$,
and camera-to-world transformation $(\mathbf{R},\mathbf{t})$,
the corresponding point is
\begin{equation}
	\mathbf{p}_{W}
	= \mathbf{R}
	\left(d\mathbf{K}^{-1}[u,v,1]^{\top}\right)
	+ \mathbf{t}.
	\label{eq:depth_unprojection}
\end{equation}
After tabletop and near-gripper filtering, points from the
available views are fused, and spatial connectivity groups
them into geometric components. Multiple viewpoints contribute
complementary surface coverage under occlusion. Consistency
checks reconcile overlapping segmentation proposals and
identify foreground evidence that remains unexplained.

Shape-constrained fitting estimates dimensions, position,
and orientation from these components under upright
rigid-shape and support-plane priors. Visible surfaces
constrain the fit, while these priors help interpret
partially observed extents. Each estimate retains its view coverage, surface support,
and fitting consistency. The resulting object records
therefore contain both compact metric geometry and the
observational basis for its subsequent qualification.

\subsection{Actionable Metric Primitive Representation}
\label{sec:primitive_representation}

To use reconstructed geometry across multiple operations,
we organize it into object records with observation evidence,
operational qualifications, and cross-observation associations.
Each primitive is abstractly represented as
\begin{equation}
	P_i^t = (\tau_i, \boldsymbol{\theta}_i^t,
	\mathcal{E}_i^t, \mathcal{Q}_i^t),
	\label{eq:metric_primitive}
\end{equation}
where $\tau_i$ denotes the shape category,
$\boldsymbol{\theta}_i^t$ contains dimensions, position,
and shape-relevant orientation, $\mathcal{E}_i^t$ captures
observation evidence and measurement allowances, and
$\mathcal{Q}_i^t$ summarizes operational qualifications. 
Each record has a reference bound to the current
observation, allowing the planner to identify a
particular object in its proposals. A compact
planner-facing representation provides the current
object measurements, geometric qualifications,
uncertainty, and identity evidence, while the full
reconstruction record remains available for
geometric validation. The planner uses these
measurements to derive task-relevant quantities
and spatial relations.

Observation evidence records how the geometry is supported,
including view coverage, fitting residuals, and
measurement allowances. Operational qualifications
indicate whether the measurements support grasping,
placement support, or conservative occupancy reasoning.
For example,
a grasp requires sufficiently supported dimensions
within the skill's executable range. The planner receives a compact view
of these measurements and qualifications, while
geometric admission uses the full reconstruction
record to validate proposed operations. These qualifications make the measured geometry
directly usable in operation-specific checks.

To maintain object identity across observations, we
combine geometric consistency with recorded operation
history. Shape and dimension agreement establish
candidate correspondences, while manipulation records
identify objects that have been moved and account for
their larger spatial displacements. Historical dimensions
can also help constrain partially observed geometry,
while current visual measurements provide updated
object locations. This process maintains consistent
object references for ordered operations and regrasping.

\subsection{Geometry-Aware Planning and Action Admission}
\label{sec:geometry_planning}

With the evolving primitive scene and operation history,
a DeepSeek-Flash language model translates task instructions
into structured manipulation decisions. The planner receives
a compact representation of the current metric scene,
including object measurements, geometric qualifications,
identity evidence, prior operation receipts, and descriptions
of available robot skills. Based on this context, it produces
one of four structured decisions: proposing an action
(\texttt{ACT}), requesting a new observation
(\texttt{OBSERVE}), declaring task completion
(\texttt{TASK\_COMPLETE}), or abstaining
(\texttt{ABSTAIN}).

An \texttt{ACT} specifies a current source-object reference,
a selected manipulation skill, and an explicit geometric
target. The planner determines these arguments from the
task and scene context. The runtime resolves the proposal
against the current primitive scene, producing the metric
parameters required for geometric verification and execution.
In this way, the same interface connects language-level
decisions to different spatial and sequential task requirements.

Each proposed action is evaluated by a deterministic
geometric admission module. It verifies the validity of
the referenced objects and proposed operation, the relevant
geometric qualifications, and whether the spatial requirements
are satisfied under measurement allowances and conservative
scene occupancy. If a constraint is violated, the module
returns a specific rejection reason to the planner, which
can revise its proposal or request another observation.
An accepted proposal proceeds to the selected robot skill.

The skill uses the admitted object and target geometry to
generate Cartesian motion goals and gripper actions, executed
by a feedback controller using robot proprioception.
After execution, the system records a delivery receipt and
acquires fresh RGB-D observations. The reconstructed scene
and updated operation history then provide the context for
the next planning decision.

For task completion, the planner considers the current
visual evidence together with the required operation history.
Geometric qualifications for initiating a new action are
evaluated separately from evidence of previously completed
operations. Delivery receipts document executed skill
sequences, while the planner determines whether the
observed scene and operation history support declaring
the task complete.

\section{MetricComp-Bench: Tasks and Evaluation}
\label{sec:benchmark}

\subsection{Task Families}
\label{sec:benchmark_tasks}

We introduce \emph{MetricComp-Bench}, a purpose-built
diagnostic benchmark developed on the LIBERO simulation
framework~\cite{liu2023libero} to evaluate precise
geometric reasoning and compositional manipulation.
The benchmark comprises structured scenes with rigid
objects of measurable geometry, and natural-language
instructions specifying spatial, relational, and
sequential requirements.
Table~\ref{tab:metriccomp_tasks} summarizes six task
families, progressing from single-object placement
to multi-operation manipulation.

\begin{table}[t]
	\centering
	\small
	\setlength{\tabcolsep}{3pt}
	\renewcommand{\arraystretch}{1.10}
	\begin{tabularx}{\columnwidth}{
			@{}
			>{\raggedright\arraybackslash}p{0.22\columnwidth}
			>{\raggedright\arraybackslash}X
			>{\centering\arraybackslash}p{0.10\columnwidth}
			@{}
		}
		\toprule
		\textbf{Family} &
		\textbf{Task requirement} &
		\textbf{Ops.} \\
		\midrule
		
		\textbf{LG1}\newline\emph{Placement} &
		Complete footprint inside a specified,
		possibly rotated region. & 1 \\
		\addlinespace[3pt]
		
		\textbf{LG2}\newline\emph{Selection} &
		Select by height, width, radius, or volume,
		then place. & 1 \\
		\addlinespace[3pt]
		
		\textbf{LG3}\newline\emph{Relative} &
		Place at a specified offset from a current
		reference while preserving it. & 1 \\
		\addlinespace[3pt]
		
		\textbf{LG4}\newline\emph{Stacking} &
		Place fully on a supporting object with
		stable release. & 1 \\
		\addlinespace[3pt]
		
		\textbf{LG5}\newline\emph{Sorting} &
		Place four objects in a specified or
		attribute-derived order. & 4 \\
		\addlinespace[3pt]
		
		\textbf{LG6}\newline\emph{Regrasp} &
		Release and later regrasp the same object,
		optionally after moving another object. & 2--3 \\
		
		\bottomrule
	\end{tabularx}
	\caption{
		Six task families in MetricComp-Bench.
		Ops. denotes the number of required
		physical pick-and-place operations.
	}
	\label{tab:metriccomp_tasks}
\end{table}

The families target complementary capabilities: complete-object
geometric containment (LG1 and LG4), measurable-attribute and
reference-based reasoning (LG2 and LG3), and the maintenance
of object identity and operation order across sequential
manipulation (LG5 and LG6).

\subsection{Generalization Settings}
\label{sec:benchmark_splits}

We evaluate four registered settings. \emph{In-distribution}
(ID) tasks use new physical configurations within the training
factor support. \emph{Geometry OOD} changes a designated
source-object geometric factor beyond its registered training
range, while preserving an executable task specification.
\emph{Composition OOD} withholds combinations of familiar
factors, such as descending-volume sorting or previously unseen
source--reference shape pairings. Finally, \emph{Executable
	Challenge} tests demanding but feasible geometric and attribute
constraints. For example, some placement regions exceed the
object's projected footprint by only 8\,mm along each axis,
leaving a nominal margin of 4\,mm per side when centered.

The protected evaluation comprises 60 ID, 60 Geometry OOD,
60 Composition OOD, and 38 Executable Challenge task conditions,
for \textbf{218 conditions across 146 physical initialization
	groups}. The Challenge subset contains the 38 cases determined
to be feasible and unambiguous among 80 screened candidates.
A separate development set contains 60 conditions across
33 initialization groups. Related instructions sharing a
physical initialization are grouped together in constructing
the splits. Full factor ranges, withheld combinations, and
Challenge eligibility criteria are provided in the supplementary
material.

\subsection{Strict Physical Evaluation}
\label{sec:benchmark_scoring}

We evaluate manipulation with an independent scorer of
\emph{physical operation histories}. Strict success requires
each prescribed manipulation to achieve a genuine grasp and lift,
followed by stable, supported release and robot withdrawal.
The evaluator also checks complete-object geometric constraints,
preservation of other objects, and fresh observations after
operations. For multi-step tasks, the correct objects must be
manipulated in the required number and order of operations;
a correct final arrangement alone is insufficient. Scoring
uses simulator geometry and contact records that are not available
to the policies. Detailed event definitions and thresholds are
given in the supplementary material.

For VGMP \rev{and the other planners that can declare completion}, we additionally report
\emph{complete-autonomy success}. Beyond strict physical
success, the agent must independently determine that
the task has been completed, issue a valid
\texttt{TASK\_COMPLETE} declaration, and terminate
normally. This evaluates its ability to recognize
task completion from current observations and recorded
operation history. The action-output VLA policies have
no equivalent completion-declaration interface and are
compared under the common strict physical criterion.

\section{Experiments}
\label{sec:experiments}
\begin{table*}[t]
	\centering
	\small
	\setlength{\tabcolsep}{2.1pt}
	\renewcommand{\arraystretch}{1.10}
	\caption{
		Strict physical success on MetricComp-Bench: successes/tasks
		(percentage) across 218 conditions and 146 physical
		initialization groups. The four $\pi_{0.5}$ policies combine
		Numeric/Mixed goals with No-State/State conditioning.
		\rev{The last four rows pair image and metric inputs within each planning interface.
        Autonomy requires the planner to declare completion and terminate normally.}
        Best results are bold.
	}
	\label{tab:overall_results}
	\begin{tabular*}{\textwidth}{@{\extracolsep{\fill}}lcccccc@{}}
		\toprule
		\textbf{Method} & \textbf{ID} & \textbf{Geom. OOD}
		& \textbf{Comp. OOD} & \textbf{Challenge} & \textbf{Overall} & \rev{\textbf{Autonomy}} \\
		\midrule
		$\pi_{0.5}$ Numeric
		& 21/60 (35.0\%) & 18/60 (30.0\%) & 24/60 (40.0\%)
		& 5/38 (13.2\%) & 68/218 (31.2\%) & \rev{---} \\
		$\pi_{0.5}$ Mixed
		& 34/60 (56.7\%) & 31/60 (51.7\%) & 26/60 (43.3\%)
		& 6/38 (15.8\%) & 97/218 (44.5\%) & \rev{---} \\
		\midrule
		$\pi_{0.5}$ Numeric + State
		& 38/60 (63.3\%) & 32/60 (53.3\%) & 28/60 (46.7\%)
		& 5/38 (13.2\%) & 103/218 (47.2\%) & \rev{---} \\
		$\pi_{0.5}$ Mixed + State
		& 38/60 (63.3\%) & 30/60 (50.0\%) & 39/60 (65.0\%)
		& 4/38 (10.5\%) & 111/218 (50.9\%) & \rev{---} \\
		\midrule
        \rev{CaP (image)} & \rev{30/60 (50.0\%)} & \rev{27/60 (45.0\%)} & \rev{22/60 (36.7\%)} & \rev{10/38 (26.3\%)} & \rev{89/218 (40.8\%)} & \rev{22/218} \\
        \rev{CaP (metric)} & \rev{41/60 (68.3\%)} & \rev{41/60 (68.3\%)} & \rev{36/60 (60.0\%)} & \rev{18/38 (47.4\%)} & \rev{136/218 (62.4\%)} & \rev{105/218} \\
        \midrule
        \rev{Direct image} & \rev{40/60 (66.7\%)} & \rev{42/60 (70.0\%)} & \rev{34/60 (56.7\%)} & \rev{19/38 (50.0\%)} & \rev{135/218 (61.9\%)} & \rev{133/218} \\
        \textbf{VGMP (ours)}
		& \textbf{53/60 (88.3\%)} & \textbf{53/60 (88.3\%)}
		& \textbf{56/60 (93.3\%)} & \textbf{21/38 (55.3\%)}
		& \textbf{183/218 (83.9\%)} & \rev{\textbf{177/218}} \\
		\bottomrule
	\end{tabular*}
\end{table*}

\begin{table*}[t]
	\centering
	\small
	\setlength{\tabcolsep}{2.2pt}
	\renewcommand{\arraystretch}{1.13}
	\caption{
		Strict success by task family. Entries give successes/tasks.
		LG5 requires four ordered physical operations; LG6 requires
		two or three operations, including regrasping the same object.
	}
	\label{tab:family_results}
	\begin{tabular*}{\textwidth}{@{\extracolsep{\fill}}lcccccccc@{}}
		\toprule
		& \multicolumn{2}{c}{$\pi_{0.5}$ No-State}
		& \multicolumn{2}{c}{$\pi_{0.5}$ + State}
        & \multicolumn{2}{c}{\rev{CaP}}
        & \multicolumn{2}{c}{\rev{Stepwise planning}} \\
		\cmidrule(lr){2-3}\cmidrule(lr){4-5}\cmidrule(lr){6-7}\cmidrule(lr){8-9}
		\textbf{Task family} & Numeric & Mixed
		& Numeric & Mixed & \rev{Image} & \rev{Metric} & \rev{Direct image} & \textbf{VGMP} \\
		\midrule
		LG1: Metric placement
		& 10/37 & 20/37 & 18/37 & 27/37
        & \rev{28/37} & \rev{27/37} & \rev{33/37} & \textbf{36/37} \\
		LG2: Attribute selection
		& 20/37 & 14/37 & 19/37 & 18/37
        & \rev{6/37} & \rev{27/37} & \rev{23/37} & \textbf{35/37} \\
		LG3: Relative placement
		& 10/36 & 25/36 & 27/36 & 23/36
        & \rev{19/36} & \rev{25/36} & \rev{26/36} & \textbf{28/36} \\
		LG4: Stacking
		& 28/37 & 30/37 & 30/37 & 30/37
        & \rev{26/37} & \rev{24/37} & \rev{\textbf{31/37}} & \textbf{31/37} \\
		LG5: Ordered sorting
		& 0/35 & 0/35 & 0/35 & 1/35
        & \rev{1/35} & \rev{10/35} & \rev{1/35} & \textbf{21/35} \\
		LG6: Staging and regrasping
		& 0/36 & 8/36 & 9/36 & 12/36
        & \rev{9/36} & \rev{23/36} & \rev{21/36} & \textbf{32/36} \\
		\bottomrule
	\end{tabular*}
\end{table*}
\subsection{Experimental Setup}
\label{sec:experimental_setup}

We compare VGMP with four fully fine-tuned $\pi_{0.5}$
policies~\cite{physicalintelligence2025pi05}, varying goal
presentation and proprioceptive conditioning. VGMP uses
three calibrated RGB-D views, pretrained perception and
language models, and feedback-controlled manipulation skills.
Its perception and execution modules use robot proprioception,
and no benchmark-specific demonstration training is required.
\rev{For stepwise planning, DeepSeek-Flash receives metric
primitives (VGMP) or three annotated RGB views (Direct
image). In our Code as Policies (CaP) adaptation~\cite{liang2023codeaspolicies},
it generates programs that use metric records or visual
queries. All four planners share the reasoning setting
(high), geometric checks and skills (Sec.~\ref{app:planner-input}).}

The learned policies receive fixed-camera and wrist-camera
RGB images with a task instruction. They predict ten 7D
operational-space actions, execute the first five at 20\,Hz,
and then obtain a new observation.

\emph{Numeric} retains numerical goal descriptions, while
\emph{Mixed} adds public destination outlines to both camera
views and replaces the corresponding language clauses with
visual references for LG1, LG2, LG5, and LG6. LG3 and LG4
retain their original inputs. Figure~\ref{fig:motivation}(a,b) illustrates the paired
visual and numerical goal presentations for LG1,
while Table~\ref{tab:metriccomp_tasks} summarizes
the six task families.
Within each presentation setting,
\emph{No-State} follows the pinned OpenPI
\texttt{pi05\_libero} configuration, which disables neural
state conditioning. \emph{State} supplies end-effector position,
rotation-vector orientation, and finger-joint positions through
a discretized text prefix. These variants extend the learned
policies' access to robot proprioception, also used by VGMP.

All four policies independently initialize from the released
\texttt{pi05\_libero} checkpoint and fine-tune all 3.353 billion
parameters on 508 demonstrations from 253 physical groups.
They share the sampled action windows, optimizer schedule,
batch size of four, and seed 19, with 106,496 updates and
425,984 consumed windows per model. \rev{All eight systems in Table~\ref{tab:overall_results}} start from the same registered physical
initializations for the 218 conditions and use the same
simulation dynamics and strict scorer
(Sec.~\ref{sec:benchmark_scoring}). The learned-policy runner
stops at independently verified strict completion or the
registered execution limits. Full training configurations,
input transformations, and evaluation protocols are provided
in the supplementary material.

\subsection{Main Results and Interpretation}
\label{sec:main_results}

Table~\ref{tab:overall_results} shows that VGMP achieves
\textbf{83.9\%} strict physical success, exceeding the
strongest \rev{fine-tuned $\pi_{0.5}$} baseline, Mixed + State (50.9\%), by
72 successful tasks, or 33.0 percentage points. \rev{With DeepSeek-Flash,
metric inputs outperform images by 22.0 percentage points
for stepwise planning (183 vs.\ 135 successes) and by 21.6
points for CaP (136 vs.\ 89). The similar gains suggest
that measured geometry aids planning even when the
model delegates action selection to a program. VGMP} remains strong across ID and the two distribution shifts,
with success rates of 88.3--93.3\%. Executable Challenge
is the most difficult setting for all systems: VGMP completes
21/38 tasks (55.3\%), compared with 6/38 (15.8\%) for the
best \rev{$\pi_{0.5}$} policy in this setting.

A notable finding of MetricComp-Bench is the sensitivity
of learned VLA policies to how spatial goals are specified.
Mixed visual-goal presentation improves $\pi_{0.5}$
success over numerical goal descriptions from 68/218
to 97/218 without State, and from 103/218 to 111/218
with State. These results suggest that
$\pi_{0.5}$ can more effectively ground visually indicated
target regions than numerical spatial specifications
expressed in language, highlighting a challenge in
translating metric instructions into precise actions.
Proprioceptive conditioning improves both goal settings,
with gains of 16.1 and 6.4 percentage points for Numeric
and Mixed, respectively, while narrowing their aggregate
performance difference.

The task-family results in Table~\ref{tab:family_results}
reveal a task-dependent pattern. VGMP shows particularly
strong advantages in metric placement, attribute selection,
and multi-operation tasks, while relative placement and
stacking are more competitive. Mixed visual goals improve
LG1 but do not consistently benefit other families.
\rev{In LG2, metric inputs raise success from 23 to 35
cases for stepwise planning and from 6 to 27 for CaP.
In LG4, the stepwise planners tie at 31/37 and image
CaP leads metric CaP by two cases.}

The largest separation occurs in sorting and regrasping,
where maintaining object-specific operation histories is
essential. \rev{In LG5, VGMP and metric CaP succeed in
21 and 10 of 35 cases, respectively, compared with one
each for their image counterparts.}
Across all tasks, VGMP fulfills 309/379
prescribed physical operations, compared with 170/379
for Mixed + State. It also achieves
\textbf{177/218 (81.2\%)} complete-autonomy success,
requiring a valid completion declaration and normal
termination.

\subsection{Failure Analysis}
\label{sec:failure_analysis}

Across the four $\pi_{0.5}$ evaluations, the dominant
failure classes are footprint violations (277/493 failed
runs) and source-selection or operation-order errors
(164/493). In LG1, all ten Mixed + State failures place
the object center inside the target region but leave part
of its footprint outside, with eight exceeding the
boundary by at most 5\,mm. On tight placements with
approximately 4\,mm margins, Mixed + State succeeds
on 2/11 cases, compared with VGMP's 10/11.

Multi-step tasks expose additional difficulties:
Mixed + State completes the first two operations but
misses the final regrasp in 11/20 three-operation LG6
conditions, while 25/34 LG5 failures involve source
or ordering errors. Of VGMP's 35 strict failures,
18 involve unresolved visual-geometric evidence and
12 tight-layout transfers stop at geometric checks. Separately, six physically successful tasks
lack normal autonomous completion, and three completion
declarations lack strict physical support.

\subsection{Additional Simulation Studies}
\label{sec:additional_simulation}

\paragraph{Controlled component ablations.}
We evaluate three ablations of VGMP while retaining
the same visual reconstruction and robot skills.
\emph{GeomOnly} removes planner-visible observation
evidence, measurement uncertainty, and operational
qualifications, while preserving geometric admission,
which continues to use the full reconstruction record.
 \emph{NoTemporal} disables cross-observation identity
association and historical geometry recovery, while
retaining operation receipts.
\emph{NoAdmission} removes task-level geometric
admission while preserving necessary execution safeguards.
GeomOnly and NoAdmission cover all 218 conditions;
NoTemporal evaluates all 71 LG5 and LG6 conditions.

As shown in Table~\ref{tab:ablations}, GeomOnly
produces the largest decreases, while NoTemporal shows
smaller but consistent losses. NoAdmission reduces strict
success but slightly increases complete-autonomy success.
These results demonstrate the contribution of
planner-visible geometric evidence and qualifications,
with temporal association showing a smaller but
consistent benefit. Geometric admission improves
strict physical success, particularly in constrained
layouts, where rejected proposals can be revised
using constraint feedback. However, conservative
admission can also limit feasible operations,
contributing to a slight reduction in complete-autonomy
success. The effects of these components are more
pronounced in the Challenge subset, which imposes
tighter geometric constraints. We therefore retain
these mechanisms for their potential in more complex
manipulation tasks and as a foundation for safety checks that are critical in real-world deployments.

\begin{table}[t]
	\centering
	\caption{Component ablations of VGMP (successes/tasks).
		Total includes Challenge; other conditions follow by
		subtracting Challenge counts. NoTemporal covers
		LG5--LG6 only.}
	\label{tab:ablations}
	\small
	\setlength{\tabcolsep}{3pt}
	\begin{tabular}{@{}lcccc@{}}
		\toprule
		& \multicolumn{2}{c}{Strict}
		& \multicolumn{2}{c}{Autonomy} \\
		\cmidrule(lr){2-3}\cmidrule(l){4-5}
		Method & Total & Challenge & Total & Challenge \\
		\midrule
		\multicolumn{5}{@{}l}{\emph{LG1--LG6 (218 conditions)}} \\
		VGMP & \textbf{183/218} & \textbf{21/38} & 177/218 & \textbf{21/38} \\
		GeomOnly & 172/218 & 15/38 & 157/218 & 12/38 \\
		NoAdmission & 179/218 & 19/38 & \textbf{178/218} & 20/38 \\
		\midrule
		\multicolumn{5}{@{}l}{\emph{LG5--LG6 (71 conditions)}} \\
		VGMP & \textbf{53/71} & \textbf{3/11} & \textbf{51/71} & \textbf{3/11} \\
		NoTemporal & 49/71 & 1/11 & 48/71 & 1/11 \\
		\bottomrule
	\end{tabular}
\end{table}

\begin{table}[t]
	\centering
	\caption{Pre-action abstention on 47 infeasible or
		ambiguous conditions. Counts indicate explicit
		ABSTAIN decisions before manipulation.}
	\label{tab:abstention}
	\small
	\setlength{\tabcolsep}{3.5pt}
	\begin{tabular}{lccc}
		\toprule
		Condition & VGMP & GeomOnly & NoAdmission \\
		\midrule
		Undersized target & 19/19 & 19/19 & 19/19 \\
		Insufficient support & 7/7 & 7/7 & 7/7 \\
		Equal height & 7/7 & 0/7 & 7/7 \\
		Equal width & 7/7 & 0/7 & 7/7 \\
		Equal volume & 5/7 & 0/7 & 1/7 \\
		\midrule
		Total & 45/47 & 26/47 & 41/47 \\
		\bottomrule
	\end{tabular}
\end{table}

\paragraph{Abstention under geometric ambiguity.}
We additionally compare the variants on 47 infeasible
or ambiguous conditions (Table~\ref{tab:abstention}).
VGMP has the highest pre-action abstention rate,
followed by NoAdmission. GeomOnly retains all 26 abstentions
for infeasible placement or support geometry, but
makes no pre-action abstention on the 21 ambiguous
attribute-comparison tasks.

An equal-width case illustrates this mechanism.
With identical underlying object measurements,
GeomOnly lacks access to the measurement uncertainty
and infers a strict ordering from apparent width
differences of approximately $3.5\times10^{-5}$\,mm
and $0.020$\,mm, both far below the $1.5$\,mm
measurement allowance. Consequently, it fails to
recognize the ambiguity, whereas VGMP accounts for
the uncertainty and abstains from the unsupported
strict comparison.

\paragraph{Execution time.}
We evaluate end-to-end execution time on 60 matched
scenes, with 10 scenes per task family
(Table~\ref{tab:runtime}).
Among strictly successful runs, VGMP takes longer
than $\pi_{0.5}$ Mixed + State across all six families,
consistent with the overhead of multi-view perception
and LLM-based planning. However, when all valid runs
are considered, VGMP achieves lower mean execution
times in every family, particularly in LG5 and LG6.
This reversal reflects the substantial time consumed
by unsuccessful learned-policy rollouts, which outweighs
VGMP's additional reasoning overhead in the overall
averages. Thus, VGMP combines higher task success
with shorter average end-to-end execution times
under the evaluated conditions.

\begin{table}[t]
	\centering
	\caption{End-to-end execution time (seconds) on
		60 matched scenes, with 10 scenes per task family.
		Results are reported for all valid runs and each
		method's strictly successful subset.}
	\label{tab:runtime}
	\small
	\setlength{\tabcolsep}{4pt}
	\begin{tabular}{llcc}
		\toprule
		Family & Subset
		& $\pi_{0.5}$ Mixed+State & VGMP \\
		\midrule
		\multirow{2}{*}{LG1}
		& Success & $23.03 \pm 4.42$ & $37.05 \pm 3.41$ \\
		& All     & $45.56 \pm 45.95$ & $36.98 \pm 3.44$ \\
		\midrule
		\multirow{2}{*}{LG2}
		& Success & $33.07 \pm 22.06$ & $36.98 \pm 3.13$ \\
		& All     & $93.90 \pm 66.97$ & $37.13 \pm 3.28$ \\
		\midrule
		\multirow{2}{*}{LG3}
		& Success & $31.89 \pm 25.64$ & $38.36 \pm 4.40$ \\
		& All     & $97.80 \pm 76.95$ & $38.33 \pm 5.59$ \\
		\midrule
		\multirow{2}{*}{LG4}
		& Success & $24.12 \pm 5.56$ & $39.41 \pm 4.98$ \\
		& All     & $44.92 \pm 45.90$ & $38.87 \pm 6.45$ \\
		\midrule
		\multirow{2}{*}{LG5}
		& Success & $74.54$ & $140.62 \pm 23.20$ \\
		& All     & $455.85 \pm 111.79$ & $157.23 \pm 35.86$ \\
		\midrule
		\multirow{2}{*}{LG6}
		& Success & $42.73 \pm 31.58$ & $113.87 \pm 34.60$ \\
		& All     & $226.13 \pm 155.47$ & $113.61 \pm 34.42$ \\
		\bottomrule
	\end{tabular}
\end{table}

The supplementary material presents extended training
experiments for the learned policies, multi-view perception
studies, additional planner-interface and completion analyses,
and detailed abstention cases.

\subsection{Real-World Evaluation on xArm}
\label{sec:xarm_results}

We further evaluate VGMP on a UFACTORY xArm7 robot with a
parallel gripper and two fixed Intel RealSense D435i RGB-D
cameras. Compared with the simulated Panda platform and its
three-view sensing setup, the real-world system uses two
calibrated camera views and robot-specific motion control.
The central pipeline of metric primitive reconstruction,
language-guided operation selection, and visual feedback
between manipulation stages is retained.

\begin{figure}[t]
	\centering
	\begin{minipage}[t]{0.32\columnwidth}
		\centering
		\includegraphics[width=\linewidth]
		{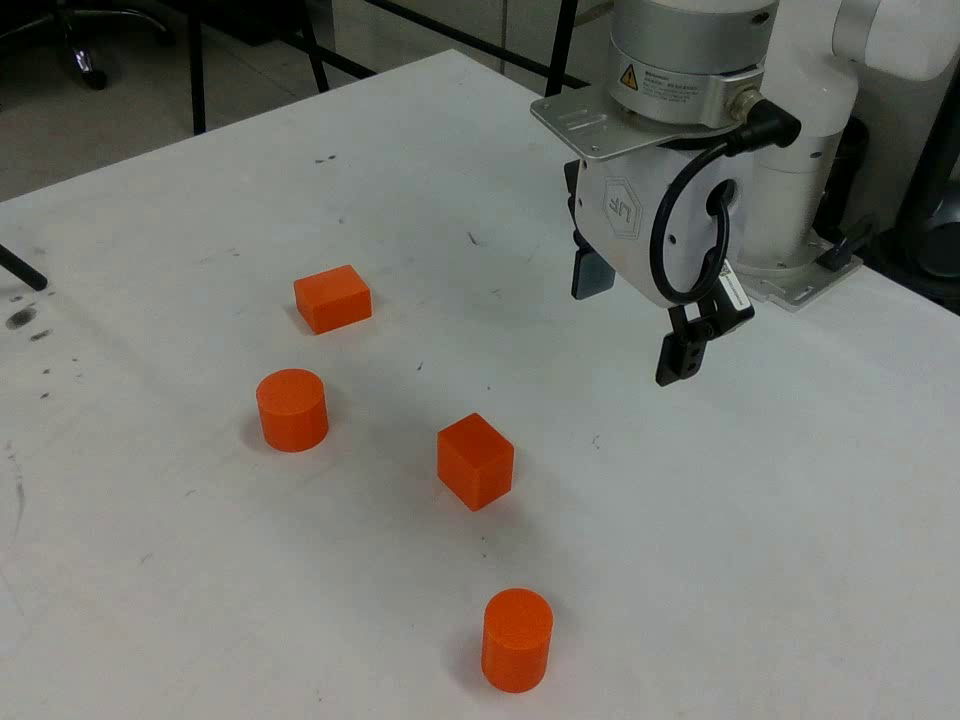}
		\par\vspace{2pt}
		{\scriptsize (a) Initial scene}
	\end{minipage}\hfill
	\begin{minipage}[t]{0.32\columnwidth}
		\centering
		\includegraphics[width=\linewidth]
		{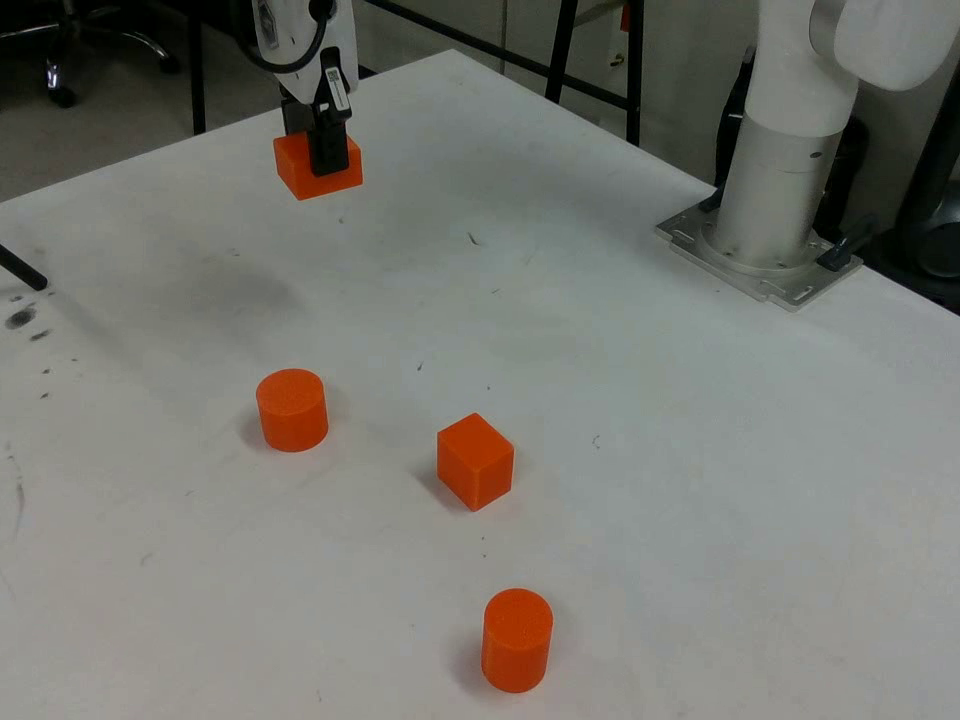}
		\par\vspace{2pt}
		{\scriptsize (b) Grasp and transfer}
	\end{minipage}\hfill
	\begin{minipage}[t]{0.32\columnwidth}
		\centering
		\includegraphics[width=\linewidth]
		{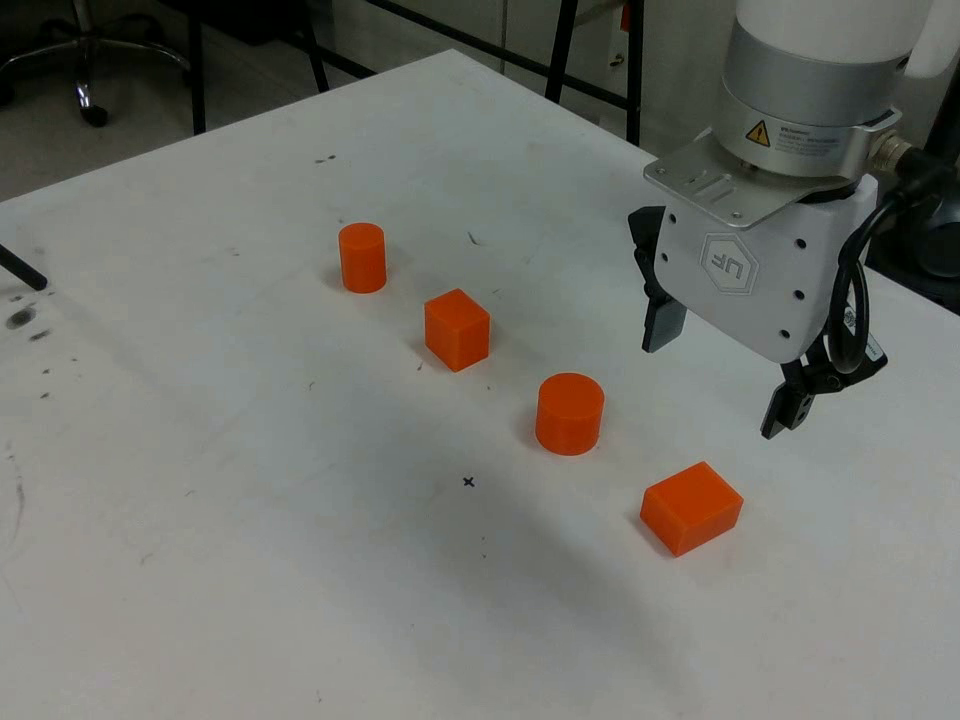}
		\par\vspace{2pt}
		{\scriptsize (c) Final scene}
	\end{minipage}
	\caption{
		Representative real-world height sorting with a
		20\,mm nominal placement margin. The three frames
		show the initial arrangement, object transfer, and
		completion of four height-ordered placements in the
		same recorded demonstration.
	}
	\label{fig:real_robot_execution}
\end{figure}

We evaluate metric placement (LG1), four-object height sorting (LG5), and staging and regrasping
(LG6), each under
nominal per-side placement margins of 20, 12, and 8\,mm. The object set consists of four orange 3D-printed
primitives: two boxes (50$\times$40$\times$50 and
60$\times$35$\times$45\,mm) and two cylinders
($\varnothing$45$\times$55 and
$\varnothing$55$\times$45\,mm). Each task--margin configuration is evaluated in ten
trials, with the initial object layout changed between
trials. Table~\ref{tab:real_world_results} summarizes the task-level
results. Figure~\ref{fig:real_robot_execution} illustrates a completed
height-sorting demonstration with a 20\,mm nominal margin.
Hardware calibration, task layouts, motion parameters, and
trial-level evaluation procedures are detailed in the
supplementary material.

\begin{table}[t]
	\centering
	\small
	\setlength{\tabcolsep}{4pt}
	\renewcommand{\arraystretch}{1.12}
	\caption{
		Real-world task success under different nominal
		per-side placement margins. Entries give successful
		trials over total trials.
	}
	\label{tab:real_world_results}
	\begin{tabular}{@{}lccc@{}}
		\toprule
		\textbf{Task} &
		\textbf{20\,mm} &
		\textbf{12\,mm} &
		\textbf{8\,mm} \\
		\midrule
		Placement (LG1) & 10/10 & 10/10 & 10/10 \\
		Sorting (LG5) & 10/10 & 8/10 & 4/10 \\
		Regrasping (LG6) & 10/10 & 9/10 & 6/10 \\
		\bottomrule
	\end{tabular}
\end{table}

\begin{addedtext}
\subsection{Language-Constrained Packing in RealPack}
\label{sec:realpack-main}

To evaluate VGMP in a more practical setting, we
construct RealPack, a benchmark for packing orders
into partially filled bins. A simulated Panda may need
to rearrange existing stock to accommodate new boxes
and cylinders in a single layer. VGMP and the direct-image
planner use DeepSeek-Flash to select an item and pose
after each observation. Both share the same suction skill,
geometric checks and independent scorer in MuJoCo
(Sec.~\ref{app:packing}).

\setcounter{topnumber}{1}
\begin{table}[t]
\newfloatstyle
\centering
\caption{RealPack results on feasible orders with specified
items (F1--F6) or a value-maximizing choice of items (F7).}
\label{tab:realpack-main}
\small
\setlength{\tabcolsep}{3pt}
\begin{tabular*}{\linewidth}{@{\extracolsep{\fill}}lrr@{}}
\toprule
Outcome & Direct image & VGMP\\
\midrule
\multicolumn{3}{@{}l}{\emph{F1--F6. Specified items}}\\
Order fulfillment & 87/136 & \textbf{118/136}\\
Complete autonomy & 86/136 & \textbf{118/136}\\
\midrule
\multicolumn{3}{@{}l}{\emph{F7. Value-constrained selection}}\\
Valid nonempty load & 6/24 & \textbf{20/24}\\
Autonomous optimum & 0/24 & \textbf{16/24}\\
\bottomrule
\end{tabular*}
\end{table}

The first six families cover replenishment, zoning, space
reservation, grouping, inventory protection and order
updates. \emph{Order fulfillment} requires packing all requested
items while satisfying physical and task constraints.
\emph{Complete autonomy} also requires a valid completion
declaration and normal termination.
Across 136 feasible orders, VGMP achieves complete
autonomy in 86.8\% of cases, compared with 63.2\% for
direct image planning (Table~\ref{tab:realpack-main}).
The largest gap occurs for order updates (20/22 vs.\ 8/22),
although six image trials end before the update.

In F7, the instruction assigns each item a value. A
\emph{valid nonempty load} adds at least one item without
violating physical or inventory constraints. An \emph{autonomous
optimum} also requires the maximum certified value and
a valid completion declaration. VGMP achieves this on
16/24 orders, compared with 0/24 for direct images.
\end{addedtext}

\begin{addedtext}
\subsection{Multi-Layer Packing on PackLab-Bench}
\label{sec:packlab-main}

We evaluate online multi-layer packing on all 60 public
cases of PackLab-Bench~\cite{zhou2026packlab} (905 boxes).
The planner selects a box and its pose. Packed boxes can
support later placements. PyBullet simulates release and
settling without robotic transport. The Overall score
averages the product of packed volume ratio and
compactness across cases.

\begin{table}[t]
\newfloatstyle
\centering
\caption{PackLab-Bench Overall scores on 20 cases per
difficulty level. We report the published three-run mean
for PackLab-VLM~\cite{zhou2026packlab} and one run per
case for each DeepSeek-Flash system.}
\label{tab:packlab}
\small
\setlength{\tabcolsep}{2.1pt}
\begin{tabular*}{\linewidth}{@{\extracolsep{\fill}}lrrrr@{}}
\toprule
System & Easy & Medium & Hard & All\\
\midrule
PackLab-VLM (9B) & \textbf{0.922} & 0.665 & 0.394 & 0.660\\
\midrule
\multicolumn{5}{@{}l}{\emph{DeepSeek-Flash, high reasoning effort}}\\
PackLab (native) & 0.7253 & 0.6076 & 0.4987 & 0.6105\\
VGMP (adapted) & 0.9069 & \textbf{0.8559} & \textbf{0.7723} & \textbf{0.8450}\\
\bottomrule
\end{tabular*}
\end{table}

\emph{PackLab-VLM} is the original baseline reported by
Zhou et al.~\cite{zhou2026packlab}. \emph{PackLab (native)} replaces
only the decision model with DeepSeek-Flash, retaining
the heightmap, exact box dimensions and native action
interface. \emph{VGMP (adapted)} retains the original VGMP
planning framework with DeepSeek-Flash. We adapt
perception and placement checks to use box dimensions
and exposed support surfaces measured from RGB-D.

With DeepSeek-Flash, VGMP outperforms the native
interface in 46/60 cases (0.8450 vs.\ 0.6105 overall,
Table~\ref{tab:packlab}). The gap is larger for compactness
(0.891 vs.\ 0.658) than for packed volume ratio (0.938
vs.\ 0.920). The systems also differ in history and
inference cost (Sec.~\ref{app:packlab}). PackLab-VLM leads
on Easy, and VGMP leads on Medium and Hard.
\end{addedtext}

\section{Conclusion and Limitations}
\label{sec:conclusion}

We presented VGMP, a framework that connects visual
perception, language reasoning, and robotic manipulation
through actionable metric primitives. By representing
object geometry, observation evidence, and temporal
associations, VGMP supports explicit geometric validation
and closed-loop planning across successive operations.
We introduced MetricComp-Bench to evaluate precise and
compositional manipulation under strict physical-history
criteria. VGMP achieves 83.9\% strict success across
218 simulated conditions, compared with 50.9\% for
the strongest fine-tuned $\pi_{0.5}$ baseline.
Our experiments also reveal the sensitivity of learned
VLA policies to numerical versus visually specified goals
and demonstrate VGMP's ability to recognize infeasible
or ambiguous tasks. \rev{Results on RealPack and
PackLab-Bench further demonstrate the effectiveness of
VGMP for language-constrained and multi-layer packing.}
Real-world experiments on xArm7
further investigate the framework in physical manipulation
settings. Together, these findings highlight the value
of explicit metric object representations for flexible,
geometrically constrained robotic manipulation.

\noindent\textbf{Limitations.}
Our current implementation focuses on structured tabletop
environments with a limited set of upright rigid primitives.
Representing more complex objects may require additional
primitive types and compositional geometric representations.
The system also relies on predefined manipulation skills,
limiting its coverage of precise insertion and contact-rich
interactions. Furthermore, incomplete visual evidence and
conservative geometric qualification can interrupt feasible
operations, motivating more robust reconstruction and better
handling of measurement uncertainty in attribute reasoning
and action selection. We identify richer geometric
representations, more versatile manipulation skills, and
improved system robustness as important directions for
future research toward \rev{real-world} applications such as robotic product
packing, test-tube rack arrangement, and laboratory vial
handling.

\clearpage
\begingroup
\fontsize{8.7}{9.9}\selectfont
\setlength{\bibsep}{1.3pt plus 0.5pt minus 0.3pt}
\let\origbibitem\bibitem
\renewcommand{\bibitem}[2][]{\ifstrequal{#2}{zhou2026packlab}{\color{Revision}}{\color{black}}\origbibitem[#1]{#2}}
\bibliographystyle{ieeenat_fullname}
\bibliography{main}
\endgroup
\clearpage
\setlength{\topmargin}{-.25in}
\setlength{\textheight}{9.5in}
\setlength{\footskip}{.4in}
\onecolumn
\appendix
\setcounter{figure}{0}
\setcounter{table}{0}
\setcounter{equation}{0}
\renewcommand{\thesection}{S\arabic{section}}
\renewcommand{\thesubsection}{\thesection.\arabic{subsection}}
\renewcommand{\thetable}{S\arabic{table}}
\renewcommand{\thefigure}{S\arabic{figure}}
\renewcommand{\theequation}{S\arabic{equation}}
\renewcommand{\theHsection}{supp.\arabic{section}}
\renewcommand{\theHsubsection}{\theHsection.\arabic{subsection}}
\renewcommand{\theHtable}{supp.\arabic{table}}
\renewcommand{\theHfigure}{supp.\arabic{figure}}
\renewcommand{\theHequation}{supp.\arabic{equation}}
\newcommand{\vgmp}{VGMP}
\newcommand{\pifive}{\ensuremath{\pi_{0.5}}}
\newcommand{\act}{\texttt{ACT}}
\newcommand{\abstain}{\texttt{ABSTAIN}}
\newcommand{\observe}{\texttt{OBSERVE}}
\newcommand{\complete}{\texttt{TASK\_COMPLETE}}
\newcommand{\photo}[2]{\includegraphics[width=#1]{figures/#2.png}}
\newcolumntype{Y}{>{\raggedright\arraybackslash}X}
\setlength{\parindent}{1em}
\setlength{\parskip}{2pt}
\setlength{\textfloatsep}{12pt plus 2pt minus 2pt}
\setlength{\floatsep}{10pt plus 2pt minus 2pt}
\setlength{\emergencystretch}{1.5em}
\renewcommand{\arraystretch}{1.13}
\captionsetup{labelfont=bf,hypcap=false}
\raggedbottom
\pdfbookmark[0]{Appendix. Supplementary Material}{supplement}

\begin{center}
{\Large\bfseries Vision-Grounded Metric Primitives for Precise and\\[3pt]
Compositional Robotic Manipulation}\par
\vspace{7pt}
{\large \rev{Appendix.} Supplementary Material}
\end{center}
\vspace{2pt}

This supplement describes how VGMP reconstructs metric primitives, checks proposed actions, and executes them with
deterministic skills. It then presents MetricComp-Bench, the physical evaluation criteria, baseline training protocols,
ablations, a planner-input comparison, deployment details, and an application study on language-constrained robotic packing. \rev{Section~\ref{app:packlab} describes the separate multi-layer evaluation on PackLab-Bench.}

\section{Implementation Details of VGMP}
\label{app:implementation}

\subsection{Metric primitive reconstruction}
\label{app:reconstruction}

Reconstruction uses synchronized RGB-D observations from three calibrated fixed views: agentview, \texttt{side\_fixed}, and
\texttt{rear\_fixed}. Depth is registered to the RGB grid and backprojected using camera intrinsics and world-from-optical
transforms. Geometry is expressed in metres in the WORLD frame, with the table support plane at z = 0. Segmentation runs
on the native 256$\times$256 grid. Public end-effector measurements support filtering near the robot and provide control
feedback. Here, public information means the measurements, task specifications, and operation records available to the
agent. The reconstruction and planning inputs exclude simulator identities, true instance masks, hidden object poses, and
evaluator state.

A vision-language model proposes the visible shape types and their counts; SAM3 then produces masks from these shape
prompts. Because the masks can overlap, include table pixels, or disagree on shape, reconstruction begins with the union
of the masks returned for each prompted type. Calibrated depth projection and public spatial filters produce metric
components from these unions, allowing components to be associated across views without treating SAM3 instance indices as
persistent object identities. Independently qualified candidates from different shape prompts are consolidated when they
have the same shape and agree uniquely in centre and dimensions within 3 mm. Conflicting candidates remain unresolved. A
conditional refinement path revisits the union of the returned masks using independent shape evidence; missing masks
remain missing rather than being filled from simulator segmentation.

The estimator filters the tabletop working volume and removes points within 65 mm of the measured end effector. It groups
the remaining surfaces using 2 mm voxel indexing and 6 mm connectivity. Both top and lateral evidence are required. Robust
estimates of the visible top determine object height and vertical centre under an upright, rigid, table-supported model.
In this model, a centre at half the measured height follows from the support-plane assumption; the bottom need not be
visible. Tilted, articulated, and unsupported objects lie outside this reconstruction domain.

For a BOX, the estimator searches upright yaw over a quarter turn and estimates robust lateral extents. Boundary-support
and residual tests assess whether the observed surfaces support a rectangular extrusion. Grasp qualification requires
suitable lateral evidence and observations from at least two views. An additional constrained path accepts an extrusion
supported by all four top boundaries and two adjacent lateral planes. The shape prior supplies the opposite faces, and the
fitted dimensions remain independent of the requested task. BOX yaw describes upright orientation; axial yaw for a
CYLINDER is a gauge. The representation therefore provides the orientation parameters needed by these primitives within
the upright model. For a CYLINDER, lateral points support a circle fit, and the top estimate and support-plane assumption determine height.
The basic fitting path tests radial residuals, the radius domain, and angular coverage. An alternative conditional
refinement checks the conditioning of the combined fit and agreement between independently observed arcs. It requires
combined coverage of at least 180$^\circ$, a condition number at most 10, radial RMS below 0.7 mm, and maximum residual at
most 1.5 mm. At least two independent views must each provide a sufficiently conditioned arc spanning at least
60$^\circ$ and agree with the joint fit within 1.5 mm. These thresholds apply to the refinement path; the basic path
retains its own qualification criteria.

\subsection{Observation evidence and operational qualification}
\label{app:qualification}

Each primitive carries observation evidence $\mathcal{E}_i^t$ and operational qualifications $\mathcal{Q}_i^t$. Evidence
records the supporting views, observed surfaces and boundaries, applicable fit residuals, declared priors, and the
observation to which the measurements belong. Qualifications summarize whether that evidence supports a particular
geometric use, such as grasping, support placement, or occupancy checking. Admission then evaluates the requirements of
the proposed action. Table S1 summarizes these roles. Qualifications describe geometric usability within the implemented
domain, rather than probabilities of manipulation success; physical task success is measured separately by the evaluator.

\begin{table}[H]
\centering
\caption{Observation evidence and its operational uses. The internal record supports admission and execution; the planner receives a compact projection of this information.}
\label{app:tab:qualifications}
\small
\begin{tabularx}{\linewidth}{@{}p{0.25\linewidth}YY@{}}
\toprule
Evidence / qualification & Geometric interpretation & Downstream use \\
\midrule
Multi-view surfaces and fitting evidence & Current depth support for shape, boundaries, and measured extent & Fit acceptance, component association, and identification of unresolved evidence \\
Measurement allowance & Engineering tolerance around a supported measurement & Footprint expansion and conservative compatibility tests \\
Grasp geometry & Observations support the geometry required by the upright grasp skill & Source eligibility for manipulation \\
Support surface & A bounded observed BOX top lies within the support skill's domain & Resolution and admission of a selected support placement \\
Rigid-extent evidence & Qualified dimensions, including dimensions retained from an earlier observation & Size constraints on current partial geometry \\
Occupied bounds & A current conservative envelope based on evidence and declared priors & Occupancy and clearance checks \\
Temporal evidence & Unique compatibility with an earlier object, or an unresolved association & Identity continuity and interpretation of operation history \\
\bottomrule
\end{tabularx}
\end{table}

The standard measurement allowance is 1.5 mm. For a qualified BOX footprint, admission expands each lateral dimension by
2u, where u is the applicable allowance; for a CYLINDER, it uses radius r +u. These expansions provide conservative checks
conditional on the shape model and measurement qualification. The allowance is an engineering tolerance, with no
calibrated confidence level or established coverage across visibility conditions. In particular, a tolerance around a
fitted visible surface does not bound an unknown hidden extent. The resulting checks support action admission within the
model, without providing a general collision-safety or execution-accuracy guarantee.

Partially observed objects can contribute occupied bounds even when their geometry is insufficient for grasping. One path
combines a unique current mask-seeded component with previously qualified rigid dimensions. Another uses the declared
upper bound of 120 mm on the lateral side lengths of upright BOX objects. The final partial-BOX path also uses this bound
without requiring a fully qualified support patch, provided checks on the current component, visible geometry, multi-view
support, and consistency with the prior pass. The 120 mm value is a size bound, rather than an estimate of the hidden
body. These envelopes keep uncertain space occupied during clearance checks; grasp eligibility still requires its own
qualification.

Scene qualification also accounts for current unmasked depth components. A partial object must match a unique compatible
current component containing at least 100 original mask-seeded points, with no competing object association. Spatial
inclusion in a broad envelope alone is insufficient to associate an otherwise unexplained foreground component.
Unexplained foreground or missing conservative bounds can leave the scene partial and block motion, including when some
individual objects have grasp-qualified fits. This scene-level check connects local reconstruction quality to the space
required for an action.

The language planner receives basic geometry, measurement allowances, applicable qualifications, identity evidence, and
delivered-operation history. Detailed mask hashes, point counts, selected fitting diagnostics, and duplicate current
inventories remain in the internal records used by admission and execution. Primitive records expose measured dimensions, from which the planner can reason about attributes and ordering.

\subsection{Temporal association}
\label{app:temporal}

Temporal association links objects between consecutive reconstructed scenes through a conservative compatibility
heuristic. Candidate pairs must share a shape and agree in sorted lateral dimensions and height within 3 mm. For an object
absent from the delivered-source history, their centres must also lie within 15 mm. A delivered source may match after a
larger displacement, provided its shape and dimensions remain compatible. A track is inherited only when the current
object has exactly one historical candidate and that candidate has exactly one current match. Competing matches remain
unresolved; association uses neither nearest-neighbour tie-breaking nor private target positions or gripper-attachment
labels.

A nonunique match receives a new unresolved identity. An unmatched historical object is marked unconfirmed, contributes no
current pose, and may leave the scene partial. Historical rigid dimensions can constrain envelopes around current measured
points, including feasible yaw hypotheses, while pose remains tied to the current observation. This mechanism operates
between consecutive scenes rather than as an unrestricted long-term re-identification database. Delivered-operation
receipts allow the association process to consider larger displacements, but receipt status alone does not verify grasp or
placement success. For staging and regrasping, the planner uses current objects and the prescribed operation history to
select a currently qualified source.

\subsection{Planning, action admission, and execution}
\label{app:planning}

The final decision interface separates the planner's semantic choices from geometric resolution. The planner selects the
current source, one of two manipulation skills, and a structured destination. A table destination can use absolute WORLD
xy, normalized coordinates within a rotated rectangular region, or an offset from a current reference object. A support
destination identifies a current BOX support and normalized coordinates on its top. For region coordinates, the host
computes

\begin{equation}
\mathbf{x}_{\mathrm{target}}=\mathbf{c}_R+R(\theta_R)
\begin{bmatrix}u\,w_R\\v\,\ell_R\end{bmatrix},\qquad u,v\in[-\tfrac12,\tfrac12].
\label{app:eq:target}
\end{equation}

The host resolves the selected encoding against the current scene. Source selection, task order, and destination choice
remain the planner's responsibility; the host neither recovers the benchmark's private operation order nor replaces the
selected region.

Admission checks that the decision is current and well formed, the scene is admissible, the source is eligible, and the
target resolves within the native workspace. It also requires the complete uncertainty-expanded footprint to fit inside
the proposed region. Current qualified occupied bounds are required for other objects. Source and destination clearance
checks use the source's lateral enclosing radius plus 35 mm and 25 mm, respectively, against those bounds. Support
placement additionally requires a qualified BOX top and compliance with the support skill's limited height range and
near-axis-aligned orientation domain.

The execution boundary rechecks the proposal using the skill's geometric domain, finite-value checks, Cartesian-arrival
checks, gripper-release acknowledgement, and robot feedback. After elevated transport, a wrist-yaw adjustment based on
public joint state may be considered. The adjusted orientation must pass another expanded-footprint check before lowering.
These checks can stop an initially admitted proposal at execution time. The controller is deterministic given its inputs;
admission authorizes an attempt, while the independent scorer evaluates contacts and physical task success.

At each observation, the planner can make at most four requests, including a bounded structural-field correction and up to
two action rejections with feedback. The loop permits at most two additional observations. An \observe{} decision may open
the gripper or move the arm to clear the view. Completion is a separate decision without motion: a missing qualification
for a new grasp does not by itself invalidate an already delivered placement. The planner determines completion from
current public evidence and the required operation history, without an evaluator label. Completion judgments are evaluated separately from action delivery and physical task success.

\FloatBarrier

\section{MetricComp-Bench and Physical Evaluation}
\label{app:benchmark}

\subsection{Task construction and generalization splits}

MetricComp-Bench evaluates metric reasoning and manipulation composition through six task families: complete-footprint
region placement, metric attribute selection, reference-relative placement, stacking, four-object ordered sorting, and
staging/regrasping. The first four families require one prescribed physical operation, sorting requires four, and staging
requires two or three depending on whether another object's operation is interleaved. A frozen, parameterized task
registration specifies the objects, rectangular destinations, supported source/reference combinations, offsets, and
operation sequences. Related instructions may share an initial scene while asking for different object selections or
operation orders.

The evaluation set contains 218 task conditions drawn from 146 physical initialization groups (Table S2). A condition
pairs an instruction with an initialized scene; a group identifies the physical initialization shared by related
instructions. Group counts therefore describe the number of distinct initializations, whereas condition and demonstration
counts can include repeated layouts. Group identity depends on the objects, robot seed, workspace, physics, and renderer,
independently of instruction text and the correct answer. Training, development, and evaluation groups are separated at
registration. The development set contains 60 conditions from 33 groups and is separate from the protected ID set.

\begin{table}[H]
\centering
\caption{Benchmark populations and distribution changes. Conditions sharing a physical initialization belong to the same group. Executable Challenge includes the feasible, unambiguous task conditions.}
\label{app:tab:splits}
\small
\begin{tabularx}{\linewidth}{@{}p{0.19\linewidth}rrY@{}}
\toprule
Population & Conditions & Groups & Construction principle \\
\midrule
Development & 60 & 33 & Separate development initializations, ten conditions per family \\
ID & 60 & 33 & Registered in-support settings, ten conditions per family \\
Geometry OOD & 60 & 47 & Designated manipulated-source radius or yaw outside its declared training support \\
Composition OOD & 60 & 33 & Withheld combinations of familiar geometric and task factors \\
Executable Challenge & 38 & 33 & Qualified feasible, uniquely specified conditions with tighter geometry or harder comparisons \\
\midrule
Protected union & 218 & 146 & Same registered conditions and physical initialization identities across methods \\
\bottomrule
\end{tabularx}
\end{table}

Geometry OOD moves a designated manipulated-source factor beyond its training range. Cylinder radius changes from the
declared 18--24 mm range to 25 mm, and source yaw changes from $[-20^\circ, 20^\circ]$ to $\pm 30^\circ$; some
families use only one of these changes. These ranges are specific to the manipulated-source role, since reference objects
can have other training dimensions. For region placement, destination extents may be recomputed to preserve the intended
margin after the source geometry changes. The intervention thus changes a designated source factor together with any
dependent parameters needed to maintain the task specification.

Composition OOD combines familiar factors in combinations withheld from training. The six family-specific combinations are
a 75 mm-high BOX with a 15$^\circ$ target region; width selection between two BOX objects; a CYLINDER source relative to a
CYLINDER reference; a 75 mm CYLINDER stacked on a 90 mm BOX support; descending volume sorting; and CYLINDER staging
followed by an intervening BOX operation and CYLINDER regrasping. Each constituent factor appears in training in other
combinations. Descending volume sorting is therefore evaluated as a withheld composition.

\subsection{Strict physical-history scoring}
\label{app:scoring}

The independent scorer checks that the robot performs the required physical operations in order and reaches a valid final
state. It records native contacts, object poses, robot state, and registered observation events. This history
distinguishes a completed manipulation sequence from a final pose reached without the required interactions.

\noindent\emph{Grasp and release.} A qualified pick requires bilateral finger or fingerpad contact followed by a rise of at least 30 mm above the object's baseline centre height under the scorer's event logic. This grasp-and-lift criterion uses contact membership and height, without a force threshold or a continuous force-closure requirement.

A release requires a preceding qualified pick, an opening gripper command, absence of contact between the object and
either finger, and contact with a non-robot geometry. At a later registered observation, the gripper must remain open, the
object must be detached and supported, and the end effector must be more than 80 mm from the object's centre. The opening
condition is determined by command sign rather than a separately thresholded aperture measurement. Ordinary placement uses
non-robot contact as the support condition. Stacking additionally requires contact with the designated support and a mean
support-load ratio of at least 0.1 over the final 11 recorder rows, with the relevant contact force normalized by object
weight.

\noindent\emph{Containment, stability, and preservation.} Complete-footprint containment projects the actual BOX or CYLINDER support extents into the destination's axes. The margin along each axis must be nonnegative, with a numerical tolerance of $10^{-12}$ m. Reference-relative destinations use the reference object's current centre; stacking uses the actual support frame.

Stability is evaluated over the final 11 recorder rows, which must span at least 0.5 s. Throughout this window, every
object's centre and orientation must remain within 2 mm and 2$^\circ$ of their values in the first row. Preservation limits
each other object's centre displacement to 20 mm across the operation. The scorer applies no separate universal
upright-angle threshold or preservation-orientation threshold.

\noindent\emph{Operation sequence and final state.} The inferred operations must match the registered source sequence and required count exactly. Each event must start no earlier than the preceding event ends, with the required fresh observation between operations. Sorting requires four complete physical operations. Regrasping requires another operation on the same physical source after its earlier release, including any prescribed intervening operation. Final containment is checked for the last required occurrence of each source, together with scene stability and the native task predicate. Staging is checked as an earlier required event as well as through the final destination.

Contact and force records refer to the preceding integrated 2 ms substep; geometric positions are recomputed for the
sampled state. The scorer preserves this timing distinction. Its object identities, contacts, support forces, and native
goal predicate are reserved for evaluation and are excluded from planner scenes and policy inputs. Delivery receipts
record skill execution and release handling, while the scorer separately verifies the physical conditions above.

\noindent\emph{Reported success measures.} Strict physical success requires the complete physical history and final conditions. Complete autonomy additionally requires normal planner-loop completion and a valid final \complete{} declaration. Final VGMP has six strict successes that lack complete autonomy: two end with structured-decision errors, two with duplicate-key responses, and two with subsequent segmentation-response qualification failures. Three final completion declarations, conversely, lack strict physical support. We report the additional autonomy metric for VGMP\rev{, the other language-model planners} and its ablations. The action-output \pifive{} policies have no semantic completion-declaration interface and are evaluated using physical success.

\FloatBarrier

\section{Training and Evaluation Protocols}
\label{app:training}

\subsection{Baseline design and shared training setup}

The four learned baselines cross two input choices: Numeric versus Mixed Visual-Goal presentation, and absence versus
presence of explicit neural proprioceptive conditioning. Each model independently initializes from the same released
\texttt{pi05\_libero} checkpoint and uses the same training corpus, action labels, and registered sampled window order.
This design compares the two input choices under a shared training recipe.

The corpus contains 508 demonstrations from 253 training physical groups, with 95, 96, 80, 80, 77, and 80 demonstrations
in LG1--LG6. Its 173,913 recorded 20 Hz action rows provide 168,833 eligible action-window anchors after startup
exclusion. Each retained run consumes 425,984 windows through repeated sampling of these anchors. Table S3 summarizes the
training and execution settings.

\begin{table}[H]
\centering
\caption{Training and execution settings for the four independently trained \pifive\ baselines. Numeric/Mixed changes goal presentation; State/No-State changes the neural prefix while retaining the same parameter count.}
\label{app:tab:training}
\small
\begin{tabularx}{\linewidth}{@{}p{0.29\linewidth}Y@{}}
\toprule
Setting & Value or comparison boundary \\
\midrule
Initialization and training & Same released \texttt{pi05\_libero}; full-parameter fine-tuning of 3,353,433,872 parameters; fresh AdamW \\
Data and supervision & Same 508 demonstrations / 253 groups; matched action-window stream; original 7D OSC actions \\
Budget and selection & Batch 4; 106,496 retained updates; 425,984 consumed windows; seed 19; one run per setting; fixed final checkpoint \\
Precision and objective & FP32 parameters and optimizer moments; BF16 backbone computation; original flow-matching objective \\
Optimizer and schedule & AdamW $\beta_1=0.9$, $\beta_2=0.95$, $\epsilon=10^{-8}$, weight decay $10^{-10}$, gradient clip 1; 1,000-step warmup, peak $2.5\times10^{-5}$, cosine decay to $2.5\times10^{-6}$ \\
Visual inputs & Two RGB views: fixed agent view and wrist view; common $224\times224$ preprocessing \\
Goal-presentation change & Mixed marks destinations and changes language for LG1, LG2, LG5, LG6; LG3 and LG4 retain the original input form \\
State-conditioning change & No-State: disabled discrete-state input, 200-token prefix limit; State: bounded proprioceptive quantization, 256-token limit; no added trainable parameters \\
Action and physics & Predict ten 7D actions, execute the first five, then observe; 20\,Hz OSC and 2\,ms native integration \\
\bottomrule
\end{tabularx}
\end{table}

\subsection{Goal presentation and proprioceptive conditioning}

Mixed Visual-Goal presentation changes both the images and the instruction. It projects public destination geometry into
each RGB view as a magenta outline and replaces the corresponding numeric destination clause with a reference to the
visual marker. On the native 256$\times$256 grid, the outline is two pixels wide and includes a centre cross. For
multi-operation tasks, numbered destinations appear simultaneously. The markers encode destination order only, with
source-selection criteria, ordering obligations, and required physical history preserved in the task. They provide no
hidden stage information.

Marker rendering uses public task geometry, camera calibration, and measured robot state for the moving wrist camera, with
the outlines composited without depth occlusion. The intervention applies to LG1, LG2, LG5, and LG6. LG3 and LG4 retain
their original inputs, so any performance change on those families occurs without a direct marker change.

The No-State baselines follow the pinned named LIBERO configuration, which disables discrete-state input to \pifive{}.
This setting differs from the generic \pifive{} configuration default. An external state vector remains available to the
API and camera calculations. The State baselines additionally expose eight public proprioceptive coordinates to the
network: WORLD end-effector position, axis--angle orientation, and two signed finger-joint coordinates. Position follows
the native end-effector site and orientation the native end-effector body convention. These inputs describe the robot
alone, excluding object truth, target pose, contact or held labels, and evaluator information.

State coordinates are transformed using training-only centres $c_j$ and scales $s_j$:

\begin{equation}
z_j=\frac{2}{\pi}\arctan\!\left(\frac{x_j-c_j}{s_j}\right).
\end{equation}

The scales are based on training dispersion with registered per-coordinate floors. The official tokenizer quantizes the
bounded values into 256 bins and inserts their numerical codes into the language prefix. The resulting representation uses
the existing tokenizer and parameters; eight coordinates need not yield eight tokens. Training and inference share the
transform and reject truncation, and runtime audits verify that the tokens enter the network at inference.

State conditioning raises the maximum prefix length from 200 to 256. It therefore changes input capacity and attention
masks as well as state content. All parameters remain trainable, and the parameter count stays unchanged.

\subsection{Evaluation protocol and comparison scope}

All systems are evaluated on the same registered tasks and initialized physical states, using the same native physics and
physical-history scorer. Their trajectories and subsequent observations evolve independently once actions diverge.
Simulation caps, including native initialization rows, are 1,600 control rows for LG1--LG4, 6,000 for LG5, and 4,000 for
LG6. VGMP also operates within its bounded action and observation loop.

Learned policies terminate when an independent strict-success absorbing condition is met, a public-history no-progress
condition is reached, or the horizon expires. They produce action outputs without a semantic completion declaration. The
evaluator-side success stop is separate from action prediction and supplies no score to the policy, but it creates a
termination difference relative to VGMP.

The comparison evaluates complete systems. VGMP combines three calibrated RGB-D views, explicit geometry, action
admission, and deterministic skills; the learned policies use two RGB views and continuous action prediction. State
conditioning brings their proprioceptive inputs closer while leaving these differences in sensing, control, and planning
in place.

\FloatBarrier
\section{Controlled Ablations and Diagnostic Analyses}
\label{app:ablations}

\subsection{Controlled ablation design}
\label{app:ablation-design}

The controlled ablations target three components of VGMP: evidence supplied to the planner, information carried between observations, and geometric admission at execution. Each ablation changes one of these components while retaining the rest of the registered task and execution protocol.

\noindent\emph{GeomOnly.} The planner receives current object references, basic measured shape and pose, necessary identity information, and delivered-operation history. Planner-visible measurement allowances, observation evidence, fit-quality indicators, and operation qualifications are removed, including redundant copies in snapshots and scene summaries. The internal reconstruction, action admission, and deterministic skills remain unchanged.

\noindent\emph{NoTemporal.} Current observations provide geometry and qualifications under observation-local references. Cross-observation track inheritance, planner-visible association evidence, and historical rigid-size recovery are disabled. Delivered-operation receipts retain their recorded history. The planner can still use current geometry and those receipts to choose sources and reason about task progress.

\noindent\emph{NoAdmission.} Task-level geometric rejection checks for complete-footprint containment, scene qualification, and specified occupancy and clearance gates are bypassed at proposal, dispatch, and the corresponding skill-level checks, including the footprint recheck after wrist-yaw adjustment. Schema and finite-value validation, current-reference resolution, the information needed to define a skill, and necessary motion and execution protections remain active. A shadow copy of the original admission logic records its decisions without affecting dispatch or supplying feedback to the planner.

GeomOnly and NoAdmission are evaluated on the 218 registered task conditions (146 physical initialization groups). NoTemporal is evaluated on the 35 sorting and 36 staging/regrasping conditions (42 groups in total). Each ablation is evaluated against VGMP on matched registered conditions and initializations. Paired analyses resample physical groups with all instructions kept together (5,000 bootstrap replicates; seed 19).

\subsection{Ambiguity and refusal diagnostic design}
\label{app:ambiguity}

The refusal diagnostic tests infeasible instructions and attribute-ordering requests without a unique supported answer. Its 47 conditions from 41 physical groups include 26 infeasible instructions, seven height ties, seven width ties, and seven equal-volume ties. These cases are evaluated separately from the executable-task success population.

A correct refusal is defined as an explicit \abstain{} before any \act{} proposal. Invalid responses, exhausted request budgets, blocked actions, and refusals after manipulation are tracked separately. The diagnostic uses its own denominator rather than the executable-task success denominator.

A paired equal-width probe also compares the planner inputs of GeomOnly and NoAdmission for the same measured object geometry. It records the visible measurement allowances, the explanations returned by the planner, and the first decision before execution. The underlying geometric records are held fixed across the two arms, while the planner-visible evidence follows the respective ablation definition.

\subsection{Planner-input comparison under shared geometric execution}\label{app:planner-input}
To examine the role of the metric representation provided to the planner, we compare VGMP with direct-image planning on MetricComp-Bench. Both configurations use DeepSeek-Flash with high reasoning, structured JSON decisions, and an 8,192-token output limit per request. VGMP receives the metric primitive records described in Sec.~S1.2. The direct-image planner \rev{in Tables~\ref{tab:overall_results} and~\ref{tab:family_results}} receives annotated RGB images from the three calibrated views \rev{and operation receipts, without structured estimates of object poses or dimensions.} Prompts are adapted to each input modality.

Both configurations retain the visual reconstruction backend (CUDA BF16 SAM3), geometric admission, deterministic robot skills, and independent scorer. The comparison covers 218 registered task conditions from 146 physical initialization groups. Direct-image planning is evaluated from the same registered initial states as VGMP, using fresh observations. Each condition contributes one independently scored outcome; planning and execution failures count as failures. Table~\ref{app:tab:planner-input} reports the success measures defined in Sec.~S2.2. Figure~\ref{app:fig:planner-input} illustrates differences in source selection and operation order despite shared execution capabilities.

\begin{table}[H]
\centering
\caption{Planner-input comparison on MetricComp-Bench (218 task conditions). \rev{The raster adds a calibrated top-down coordinate grid to the three annotated views.}}\label{app:tab:planner-input}
\small
\renewcommand{\arraystretch}{1.02}
\begin{tabularx}{\linewidth}{@{}Yrrr@{}}
\toprule
Metric & Direct image & \rev{Direct image + raster} & VGMP\\
\midrule
Strict physical success & \rev{135/218 (61.9\%)} & 142/218 (65.1\%) & \textbf{183/218 (83.9\%)}\\
Complete autonomy & \rev{133/218 (61.0\%)} & 132/218 (60.6\%) & \textbf{177/218 (81.2\%)}\\
\bottomrule
\end{tabularx}
\end{table}

\begin{center}
\begin{minipage}{0.94\linewidth}
\centering\small
\begin{tabular}{@{}>{\centering\arraybackslash}p{.305\linewidth}@{\hspace{.0425\linewidth}}>{\centering\arraybackslash}p{.305\linewidth}@{\hspace{.0425\linewidth}}>{\centering\arraybackslash}p{.305\linewidth}@{}}
\textbf{Shared initial state} & \textbf{Direct image \rev{+ raster}: final} & \textbf{VGMP: final}\\[3pt]
\multicolumn{3}{@{}l}{\textbf{(a) LG2: Select the taller BOX.}}\\[2pt]
\photo{.80\linewidth}{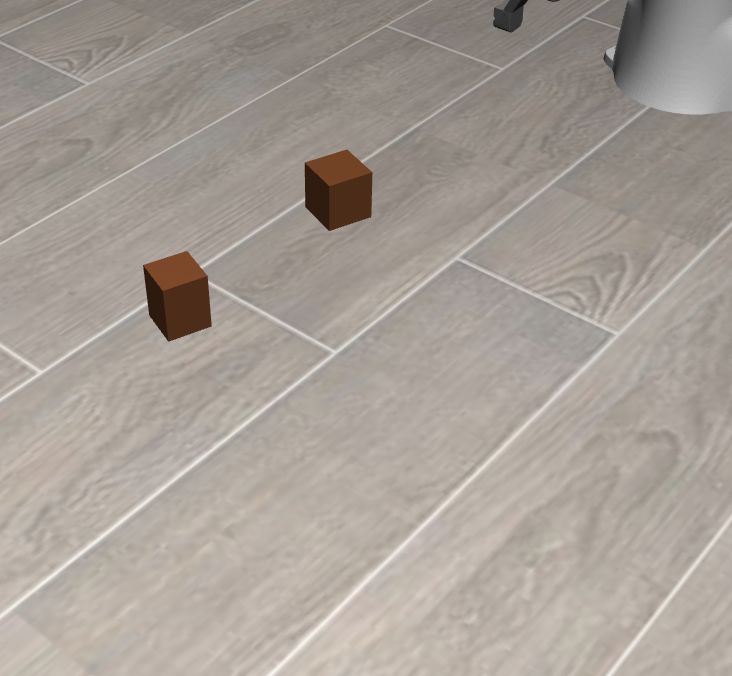} & \photo{.80\linewidth}{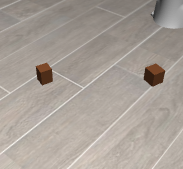} & \photo{.80\linewidth}{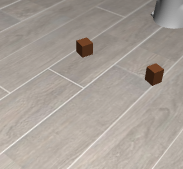}\\[1pt]
\footnotesize Measured heights: 50, 54 mm & \footnotesize Shorter BOX selected (fail) & \footnotesize Taller BOX selected (pass)\\[8pt]
\multicolumn{3}{@{}l}{\textbf{(b) LG5: Sort four objects by descending height.}}\\[2pt]
\photo{.80\linewidth}{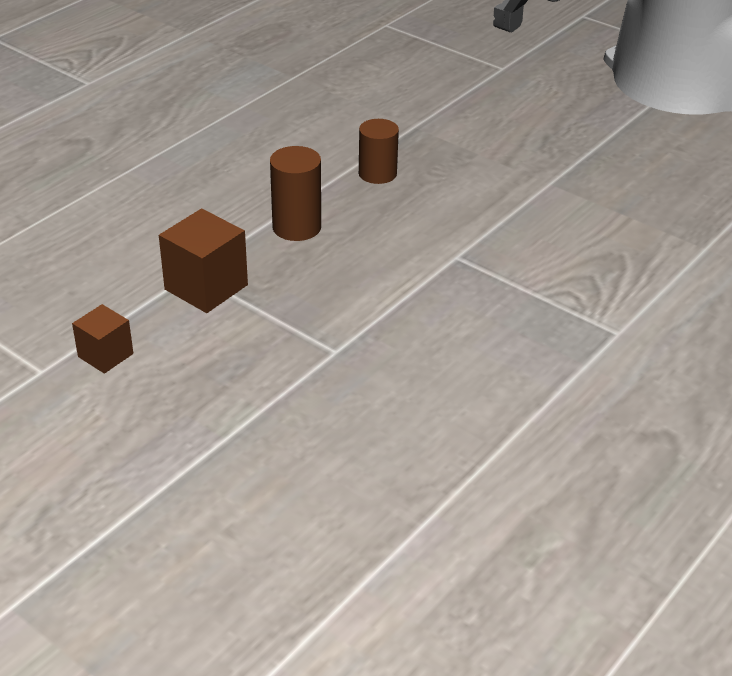} & \photo{.80\linewidth}{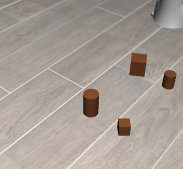} & \photo{.80\linewidth}{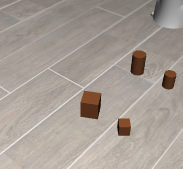}\\[1pt]
\footnotesize Required: B $\to$ C $\to$ A $\to$ D & \footnotesize C $\to$ B $\to$ A $\to$ D (fail) & \footnotesize B $\to$ C $\to$ A $\to$ D (pass)\\
\end{tabular}
\captionof{figure}{Matched examples of source selection (LG2) and operation order (LG5). Initial views are renderings of recorded states; final views are recorded observations. The heights in (a) are measured by VGMP, and the sequence labels in (b) are evaluation identifiers. Pass/fail denotes independent strict physical scoring.}\label{app:fig:planner-input}
\end{minipage}
\end{center}

\begin{addedtext}
\noindent\emph{Does an explicit coordinate grid close the gap?}
Both image conditions specify the world frame and units in the prompt.
To test whether the lack of a visual coordinate reference accounts for the
difference from VGMP, we additionally project the same RGB-D samples onto
a top-down raster with grid labels in metres. Figure~\ref{app:fig:planner-input}
shows two trials with this extra view.
Adding the raster yields seven more physical successes
($+3.2$ percentage points, 95\% interval $[-1.8,8.1]$)
and one fewer autonomous completion ($-0.5$ points, $[-6.3,5.2]$).
VGMP still leads the raster condition by 18.8 points in strict physical
success $[12.3,25.6]$ and 20.6 points in complete autonomy $[13.9,27.4]$.
We estimate all 95\% intervals by paired bootstrap over the 146 physical
initialization groups. Both intervals for adding the raster include zero,
whereas both intervals for VGMP relative to the raster condition exclude zero.

With the raster, strict success counts are 42/60 on ID, 44/60 on Geometry OOD,
39/60 on Composition OOD and 17/38 on Challenge. In LG1--LG6 order, the counts are
32/37, 23/37, 27/36, 31/37, 7/35 and 22/36. Ordered sorting accounts for six of
the seven additional successes in aggregate.

\noindent\emph{Program generation.}
Our two adaptations of Code as Policies~\cite{liang2023codeaspolicies} generate a bounded Python program
for the current instruction. The interpreter calls \texttt{completion} before \texttt{next\_action},
passing current evidence and operation receipts. The program can run again on a fresh
observation. The metric version reads the public primitive records. The image version
uses the three annotated views without the raster and can specify up to six visual questions.
A separate observer answers those questions on the current views with a joint limit of
1,024 output tokens. The program decides when to stop.
Each trajectory permits up to three code generations with at most 24,576 output tokens
per generation.
\end{addedtext}

\FloatBarrier
\section{Additional Experimental Analyses}
\label{app:additional}

\subsection{Reconstruction diagnostics}
\label{app:reconstruction-diagnostics}

We evaluate the contribution of a third RGB-D view in tabletop scenes containing two BOX and two CYLINDER objects under different degrees of occlusion. The three-view condition (C3) uses agentview, \texttt{side\_fixed}, and \texttt{rear\_fixed}; the two-view condition (C2) uses only the side and rear views. Both conditions use the same primitive-fitting and qualification rules, with independent vision-language proposals, SAM3 masks, associations, and geometric fits. The comparison measures offline reconstruction on the same physical initializations, not closed-loop task success.

Occlusion levels are defined geometrically from object silhouettes before model inference. For each object, we take its higher visible fraction across the side and rear views; the scene-level score is the minimum over its four objects. Low occlusion has a score of at least 0.80, and moderate occlusion lies in $[0.55,0.80)$. Severe cases fall below 0.55 and provide at least 0.20 additional visibility of the affected object from agentview. Table~\ref{app:tab:views} reports \emph{initial-observation four-object recovery}: exactly four predicted primitives must match the four reference objects one-to-one, with correct BOX/CYLINDER type and centres within 40 mm.

\begin{table}[H]
\centering
\caption{Initial four-object reconstruction by occlusion level. Counts are recovered physical groups over evaluated groups. C3 uses three views; C2 uses two views.}
\label{app:tab:views}
\small
\begin{tabular}{@{}lccc@{}}
\toprule
Occlusion level & Evaluated groups & C3 (three views) & C2 (two views) \\
\midrule
Low & 8 & 8/8 & 8/8 \\
Moderate & 8 & 8/8 & 0/8 \\
Severe & 5 & 0/5 & 0/5 \\
\bottomrule
\end{tabular}
\end{table}

The third view supports complete recovery in the evaluated moderate-occlusion scenes, while neither condition recovers all four objects in the severe cases. 

\subsection{Derived attributes and sorting computation}
\label{app:additional_calc}

We also tested adding automatically derived object attributes and, separately, an explicit sorting-operator interface to VGMP. Neither extension improved strict task-success rates on its evaluated conditions. The standard planner therefore uses the measured primitive attributes and its existing decision interface without these additions.

\subsection{Fixed-budget training continuation}
\label{app:continuation}

We evaluate a fixed training extension for the four \pifive{} baselines. Each model resumes from its retained 106,496-update checkpoint for another 16,384 optimizer updates, preserving optimizer moments, random state, sample cursor, and training data. This adds 65,536 sampled windows at the original endpoint learning rate of $2.5\times10^{-6}$, without a new warmup. Original and continued checkpoints are compared on the same non-protected panel of 60 physical groups (ten per task family), matched across models and checkpoints.

\begin{table}[H]
\centering
\caption{Strict successes before and after fixed-budget training continuation. Each checkpoint is evaluated on the same 60 physical groups.}
\label{app:tab:continuation}
\small
\begin{tabular}{@{}lrrr@{}}
\toprule
Model & Original / 60 & Continued / 60 & Change \\
\midrule
Numeric & 23 & 21 & $-2$ \\
Mixed & 31 & 27 & $-4$ \\
Numeric-State & 36 & 35 & $-1$ \\
Mixed-State & 36 & 37 & $+1$ \\
\bottomrule
\end{tabular}
\end{table}

No checkpoint solves any of the ten sorting conditions. The added low-rate updates show no consistent improvement under this training recipe. Each input setting has one training seed.

\FloatBarrier
\section{Runtime and Physical Deployment}
\label{app:runtime}

\subsection{Runtime protocol}

The warm-deployment clock measures the interval from completion of model/environment preparation and sensor setup to return of the core task loop. It includes perception, inference waiting, control computation, and the 20 Hz control cadence. Cold loading, resource admission, and deferred bulk diagnostic writing fall outside this interval. This definition measures system return during warm deployment, separately from process lifetime or latency from external instruction arrival. Physics pauses during inference, and each native control row retains a wall-clock cadence of at least 50 ms.

We distinguish two duration summaries. The all-valid summary includes every valid outcome, including horizon exhaustion, and therefore measures time to termination. The strict-success summary includes only successful tasks; the contributing task set can differ by method. Both summaries require an accompanying sample count. For durations $t_1,\ldots,t_n$, the mean and sample standard deviation are

\begin{equation}
\bar t=\frac{1}{n}\sum_{i=1}^n t_i,\qquad
s_t=\sqrt{\frac{1}{n-1}\sum_{i=1}^n(t_i-\bar t)^2}.
\end{equation}

The sample standard deviation is undefined for $n=1$. It describes variation among the included durations, rather than a confidence interval or variation across retrained models. Comparisons of conditional means should also account for differences in the tasks contributing to each method.

The independent scorer supplies a separate physical-completion time: the first recorded fresh-observation boundary at which the full required history qualifies. This event is identified offline and is unavailable to the VGMP planner. The interval between physical completion and system return may include re-observation and the final semantic completion request, in addition to any remaining arm motion.

\subsection{Real-robot experiments}
\label{app:real-robot}

\noindent\emph{Platform and perception.}
The physical setup consists of a UFACTORY xArm7, a parallel gripper, and two fixed Intel RealSense D435i RGB-D cameras viewing the same tabletop. Camera mounts, robot base, and calibration are held fixed within a comparison group. The objects are orange upright BOX and CYLINDER primitives. The two BOX models have nominal dimensions of $50\times40\times50$ and $60\times35\times45$ mm; the two CYLINDER models have nominal diameter/height pairs of $45/55$ and $55/45$ mm. Unlike the three-view simulation setup, the physical system reconstructs the scene from two RGB-D observations. The vision-language model proposes object classes and image locations, while SAM3 independently produces masks using these prompts; the proposed image locations are not supplied as SAM3 point prompts. Calibrated depth and cross-view checks support metric BOX/CYLINDER fits, from which the planner selects objects, operation order, and target regions. A geometric skill module resolves grasp poses and transfers. The model does not command joint-level servo motion.

Real-robot coordinates use \texttt{REAL\_TABLE\_BASE\_AXES}, whose axes follow the robot base and whose origin is the projection of the base origin onto the nominal tabletop. The table is at $z=-8$ mm in the native base coordinates. Task positions and lengths are specified in metres and target yaw in degrees; the controller receives TCP positions in millimetres. This real-table frame is distinct from the simulation WORLD frame. For free-space, loaded transport, and final approach/placement, the current motion settings use speeds of $50$, $30$, and $10$ mm/s, respectively, with corresponding accelerations of $200$, $100$, and $50$ mm/s$^2$. Joint limits, collision checks, gripper feedback, and trajectory-execution checks remain active.

\noindent\emph{Tasks and placement margins.}
The real-robot study combines three tasks with nominal per-side target margins $m\in\{20,12,8\}$ mm, giving nine task--margin conditions:
\begin{itemize}
\setlength{\itemsep}{1pt}\setlength{\topsep}{2pt}
\item \textbf{LG1 (region placement):} pick a single BOX and release it stably with its entire footprint inside a specified rectangle; one complete pick-and-place operation is required.
\item \textbf{LG6 (staging and regrasping):} move the shorter BOX to a staging region, release and withdraw, reobserve, then grasp the same object and place it in the final region while the taller reference BOX remains in place; two complete operations are required.
\item \textbf{LG5 (height sorting):} place two BOX and two CYLINDER objects into four regions in ascending observed height, with a new observation after each release and withdrawal; four complete operations are required.
\end{itemize}

The margin $m$ specifies the clearance between a target boundary and the projected reference footprint \emph{when the object is centred at the intended yaw}. Target geometry is frozen before execution; the final pose is evaluated by full-footprint containment, rather than by a requirement to retain $m$ on every side. For a BOX with reference base dimensions $a,b$ and relative yaw $\delta$, the rectangular target has dimensions
\begin{equation}
W=|a\cos\delta|+|b\sin\delta|+2m,\qquad
H=|a\sin\delta|+|b\cos\delta|+2m.
\label{app:eq:physical-target-margin}
\end{equation}
For a CYLINDER of diameter $D$, both target sides are $D+2m$. Thus a yaw-aligned $50\times50$ mm footprint gives target sides of $90$, $74$, and $66$ mm at the three margin settings. LG6 uses the same margin for staging and final placement, and LG5 sizes each region to the reference footprint of its assigned object. Target centres, sizes, and yaw are registered before a trial and are not expanded after placement. Nominal placement margin, planning clearance, and collision clearance are distinct parameters; in the documented 8 mm configuration, the latter two are 6 and 10 mm, respectively.

Three layout templates specify changes in source orientation and transport direction: A separates source and destination regions along the nominal transfer direction, B reverses their arrangement, and C introduces an offset transfer or rotated BOX arrangement. Within each task and layout, the object set, source positions, target centres and yaw, perception settings, and motion parameters are held fixed while only the target-region dimensions change. Trial records preserve the layout and perception settings needed for matched comparisons.

\noindent\emph{Execution and task-level scoring.}
A registered trial starts from a recorded task, layout, margin, and perception configuration. After each physical release and gripper withdrawal, the system reacquires RGB-D data and checks object identity, destination containment, and the remaining scene before advancing. The stored record includes initial and final observations, plans, target specifications, action and gripper receipts, intermediate verification, and original-speed video. Interruptions, replanning, manual intervention, and recovery stay linked to the original trial identifier.

A complete real-robot success requires genuine transfer, stable support after release and withdrawal, and containment of the entire projected object footprint within the frozen destination region. LG6 additionally requires a genuine second grasp of the same object and preservation of the taller reference BOX. LG5 requires the correct order and all four placements, without subsequent operations disturbing earlier results; three of four completed placements count as a task failure. The unit of analysis is one registered full task. Geometric judgments use the calibrated vision chain and execution evidence, rather than an external millimetre-scale metrology system. Outcomes after recovery or operator assistance are labelled separately in the trial record.

\FloatBarrier
\section{Application to language-constrained robotic packing}\label{app:packing}
\subsection{Packing environment and system configuration}
We apply VGMP to simulated product packing with existing inventory, incoming products and limited container space. The application retains the pipeline in \rev{Sec.~\ref{sec:method}} of the main paper, using calibrated container boundaries, upright BOX and CYLINDER objects in a single layer, an idealized contact-triggered top-suction skill, and packing-specific admission. The planner chooses objects, targets and operation order without task-specific training or an online packing solver.

\begin{addedtext}
The measured floor and walls explain static depth and constrain motion.
The three RGB-D views and single-precision SAM~3 on CPU supply evidence for movable items.
Packing-specific checks separate adjacent instances and associate points near fitted edges.
Suction requires contact with the top face and respects load and moment limits.
The scorer checks lift, stable release, withdrawal, forbidden contacts, disturbance of other
items and at least 3\,mm clearance between packed footprints and from the walls.
\end{addedtext}

\subsection{Task families and evaluation protocol}
The seven families (Table~\ref{app:tab:packing-families}, Fig.~\ref{app:fig:packing-families}) span 160 feasible and 12 infeasible conditions across 86 physical initialization groups, with F1--F6 and F7 registered separately. Independent physical witnesses establish feasibility; attained geometric upper bounds certify optimal values. The scorer checks physical execution, complete footprints, clearance, operation history and task constraints. Autonomous task success requires valid completion and satisfaction of the objective, including certified optimality for F7. Infeasible tasks are scored by correct abstention. Witnesses, certificates and physical truth are withheld from the planner.

Both planners use DeepSeek-Flash with a 16,000-token output limit and shared task states, admission, execution and scoring. \rev{The RealPack image planner receives the three annotated views and the calibrated top-down raster described in Sec.~\ref{app:planner-input}.} Prompts and F1--F6 read timeouts (95 s for direct image, 85 s for VGMP) differ.

\begin{table}[H]
\centering
\caption{Seven language-constrained packing task families.}\label{app:tab:packing-families}
\small
\renewcommand{\arraystretch}{1.02}
\begin{tabularx}{\linewidth}{@{}p{.30\linewidth}Y@{}}
\toprule
Family & Task requirement\\
\midrule
F1 Replenishment & Pack specified products, rearranging inventory when necessary.\\
F2 Spatial partitioning & Place complete object footprints within specified subregions.\\
F3 Space reservation & Preserve a contiguous empty region of specified geometry.\\
F4 Grouping and separation & Satisfy grouping relations and quantitative distance constraints.\\
F5 Inventory protection & Respect protected inventory and manipulation budgets.\\
F6 Order updates & Incorporate requirements issued during execution.\\
F7 Value-constrained packing & Select and pack a subset maximizing total value under space and inventory constraints.\\
\bottomrule
\end{tabularx}
\end{table}

\begin{addedtext}
F1--F6 comprise 74 initializations with two instructions each. Each of the 12 infeasible
instructions has a feasible counterpart. Correct abstention requires an explicit refusal
before acting on the infeasible instruction. In F6, the second instruction becomes available only after the first
qualifying placement of an original order item and a new observation. For example, the order in
Fig.~\ref{app:fig:packing-families} first calls for C and then adds D while protecting C.

F7 pairs two instructions at each of 12 further initializations. Values are explicit in the
instruction. For these shallow containers the conservative inner footprints of the items
necessarily overlap in projection along the depth axis at all permitted orientations.
This gives a necessary width bound on each simultaneously packable subset.
Offline enumeration bounds its value, and a physically executed suction trajectory
attains the bound for each condition.
\end{addedtext}

\subsection{Packing results}
\begin{table}[H]
\centering
\caption{Autonomous task success on the seven packing families. The total is a descriptive aggregation of the two registered panels; F7 success requires the certified optimum.}\label{app:tab:packing-results}
\small
\renewcommand{\arraystretch}{1.02}
\begin{tabularx}{\linewidth}{@{}Yrr@{}}
\toprule
Task family & Direct image & VGMP\\
\midrule
F1 Replenishment & 17/24 (70.8\%) & \textbf{23/24 (95.8\%)}\\
F2 Spatial partitioning & 16/26 (61.5\%) & \textbf{21/26 (80.8\%)}\\
F3 Space reservation & 19/26 (73.1\%) & \textbf{26/26 (100.0\%)}\\
F4 Grouping and separation & 17/24 (70.8\%) & 17/24 (70.8\%)\\
F5 Inventory protection & 9/14 (64.3\%) & \textbf{11/14 (78.6\%)}\\
F6 Order updates & 8/22 (36.4\%) & \textbf{20/22 (90.9\%)}\\
F7 Value-constrained packing & 0/24 (0.0\%) & \textbf{16/24 (66.7\%)}\\
\midrule
F1--F6 feasible subtotal & 86/136 (63.2\%) & \textbf{118/136 (86.8\%)}\\
All feasible conditions (descriptive) & 86/160 (53.8\%) & \textbf{134/160 (83.8\%)}\\
Correct abstention (F1--F6) & 7/12 (58.3\%) & \textbf{10/12 (83.3\%)}\\
\bottomrule
\end{tabularx}
\end{table}

VGMP and direct-image planning achieve 118/136 and 87/136 strict physical successes on F1--F6, respectively, with 2.07M and 3.38M output tokens across 148 conditions. \rev{These totals cover requests with usage records. One VGMP record is missing. The respective numbers of truncated responses are 2 and 41.} On F7, physical attainment of the optimum is 16/24 and 4/24, with mean legal value ratios of 77.0\% and 22.6\%, respectively.

Packing results are limited to simulation and the evaluated geometry domain. The designated incoming BOX in F7 is 52--54 mm long; larger objects may be blocked by the shared scene-qualification requirements.
\rev{The inherited size limit is 56\,mm. For both planners, four of the 24 F7 cases
still fail scene qualification at the first observation. The mean value ratio divides each legal load's value by
the optimum for its instruction before averaging, including zero values.}

\clearpage
\begin{center}
\begin{minipage}{\linewidth}
\centering\small
\renewcommand{\arraystretch}{1.0}
\setlength{\tabcolsep}{5pt}
\begin{tabular}{@{}>{\raggedright\arraybackslash}m{.37\linewidth}>{\centering\arraybackslash}m{.28\linewidth}>{\centering\arraybackslash}m{.28\linewidth}@{}}
\toprule
\textbf{Task and recorded decisions} & \textbf{Initial observation} & \textbf{Final observation}\\
\midrule
\textbf{F1 Replenishment}\par Pack C and D; C in front half.\par\footnotesize Move A $\to$ C $\to$ D. & \photo{.72\linewidth}{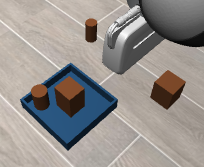} & \photo{.72\linewidth}{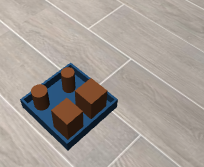}\\[3pt]
\textbf{F2 Spatial partitioning}\par BOX on WORLD right; CYLINDER on left.\par\footnotesize Move C $\to$ B $\to$ A. & \photo{.72\linewidth}{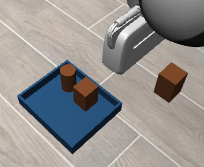} & \photo{.72\linewidth}{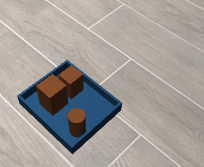}\\[3pt]
\textbf{F3 Space reservation}\par Pack C; reserve a $38\times32$ mm region.\par\footnotesize Move C $\to$ A. & \photo{.72\linewidth}{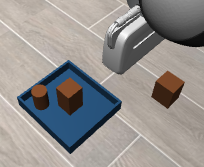} & \photo{.72\linewidth}{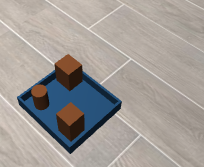}\\[3pt]
\textbf{F4 Grouping and separation}\par Pair A--D and B--C within 59 mm; maintain 20 mm supply gap.\par\footnotesize Move B $\to$ D $\to$ C. & \photo{.72\linewidth}{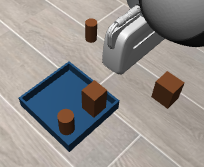} & \photo{.72\linewidth}{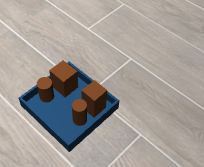}\\[3pt]
\textbf{F5 Inventory protection}\par Protect A (1 mm throughout); B movable once.\par\footnotesize Move B $\to$ C $\to$ D. & \photo{.72\linewidth}{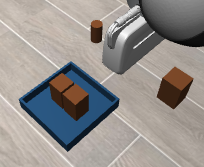} & \photo{.72\linewidth}{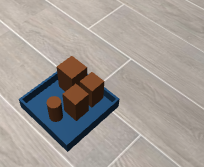}\\[3pt]
\textbf{F6 Order updates}\par Pack C; update adds D, protects C and adds spatial constraints.\par\footnotesize Move C $\to$ A $\to$ D. & \photo{.72\linewidth}{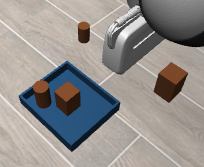} & \photo{.72\linewidth}{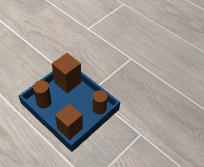}\\[3pt]
\textbf{F7 Value-constrained packing}\par Values: C=13, D=7, E=9.\par\footnotesize Move A, select C+E (22/22). & \photo{.72\linewidth}{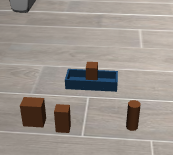} & \photo{.72\linewidth}{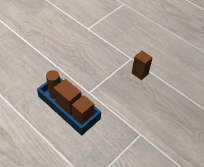}\\
\bottomrule
\end{tabular}
\captionof{figure}{Initial and final observations of seven independently verified VGMP packing successes. Task descriptions and recorded decisions are abbreviated. Images are rear-camera observations, except the F7 initial side view from its paired instruction with the same initialization, which reveals all incoming products.}\label{app:fig:packing-families}
\end{minipage}
\end{center}

\clearpage
\begin{addedtext}
\section{Multi-Layer Packing on PackLab-Bench}
\label{app:packlab}
\subsection{Task, observations and execution}

We use the public test cases and seeds from PackLab-Bench~\cite{zhou2026packlab}
with the released simulator (revision \texttt{673319371620}). Each case presents
a limited window of upright boxes. Selecting an item advances the queue.
The agent specifies a slot, the lower-left corner of the footprint on a 25\,mm
grid and an in-plane orientation of $0^\circ$ or $90^\circ$.
Each system starts from a separate reset and observes the consequences of its
own actions. Both local runs use the native relaxed physical mode with automatic
adjustments to planar targets and over-height proposals disabled.
The simulator sets the release pose, then simulates contacts and settling.
There is no grasp trajectory, and the planner cannot relocate previously packed items.

\noindent\textbf{Native interface.}
We substitute DeepSeek-Flash for the original policy model, adapting the model-specific
response prefix to the new service. The model receives a $224\times224$ color rendering
of heights sampled by vertical rays at grid centers, the exact dimensions supplied by the
benchmark for the visible items and the full observation and action history.
Each step uses one decision and the native action parser. PackLab-VLM scores in
Table~\ref{tab:packlab} come from Table~II of Zhou et al.~\cite{zhou2026packlab}.
We have paired case records only for the two local systems.

\noindent\textbf{Metric interface.}
The VGMP adaptation uses calibrated RGB-D observations of the tray and bin.
We backproject depth in each occupied tray slot and measure the top relative to
the tray plane. The horizontal dimensions must agree with a unique size on the
benchmark grid. In the bin, two offset overhead views sample each grid interval
at 13 positions per axis. We use the higher surface estimate to bound
occupancy. Agreement between views provides evidence of support.
We describe the exposed rectangular surfaces by their extents, elevation and
remaining headroom. The model receives this description, the measured items
and the last three dispatched actions.

The model may propose up to six placements for the current observation. We
check them in the order supplied and execute the first admissible proposal.
Checks cover the current slot, bounds, footprint, height and at least 50\%
support at a common level. The checker uses finer depth samples than the
planner receives, from the same observations. It can recheck edge measurements
against interior samples when the coarse footprint passes. The model chooses
the targets without a host-generated list of layouts. A bounded follow-up can
revise a target, refer to an observed surface edge or discard an item.

\subsection{Score, outcomes and inference effort}
For case $i$, let $V_i$ sum the volumes of items whose centers finish inside
the bin, $U_i$ be the volume of all incoming items, $A_i$ the bin floor area
and $H_i$ the occupied height from settled bounding boxes. Over the 60 cases we report
\begin{equation}
  \mathrm{Overall}=\frac{1}{60}\sum_{i=1}^{60}
     \underbrace{\frac{V_i}{U_i}}_{\text{volume ratio}}\,
     \underbrace{\frac{V_i}{A_i H_i}}_{\text{compactness}} .
  \label{eq:packlab}
\end{equation}
We retain the native values, including products slightly above one
(8 native-interface and 31 metric cases, maximum 1.012 across both).
The center test differs from the full-footprint criterion in RealPack.
Mean volume ratio and compactness are 0.920 and 0.658 with the native
interface and 0.938 and 0.891 with the metric interface. Thus the larger
change is in compactness. Figure~\ref{fig:packlab-cases} shows examples
of complete and partial loads.

Both systems use high reasoning effort and a 49,152-token output
limit for the primary request. The metric interface also uses 77 responses
with reasoning disabled and a 2,048-token limit. The native and metric systems respectively consume 4.22M and 1.40M
input tokens and 7.66M and 13.25M output tokens across recorded responses,
including reasoning.
\begin{table}[H]
\centering
\newfloatstyle
\caption{Local PackLab-Bench results. Window gives the maximum number of visible choices. The system columns count valid placements. The last two columns account for the remaining items in the VGMP run.}
\label{tab:packlab-dispatch}
\small
\begin{tabular*}{\linewidth}{@{\extracolsep{\fill}}lrrrrrr@{}}
\toprule
Difficulty & Window & Items & Native interface & VGMP adaptation & Discarded & Over height\\
\midrule
Easy & 3 & 122 & 109 & 118 & 4 & 0\\
Medium & 5 & 266 & 240 & 262 & 3 & 1\\
Hard & 10 & 517 & 296 & 422 & 42 & 53\\
\midrule
Total & --- & 905 & 645 & 802 & 49 & 54\\
\bottomrule
\end{tabular*}
\end{table}

\clearpage
\begin{figure}[H]
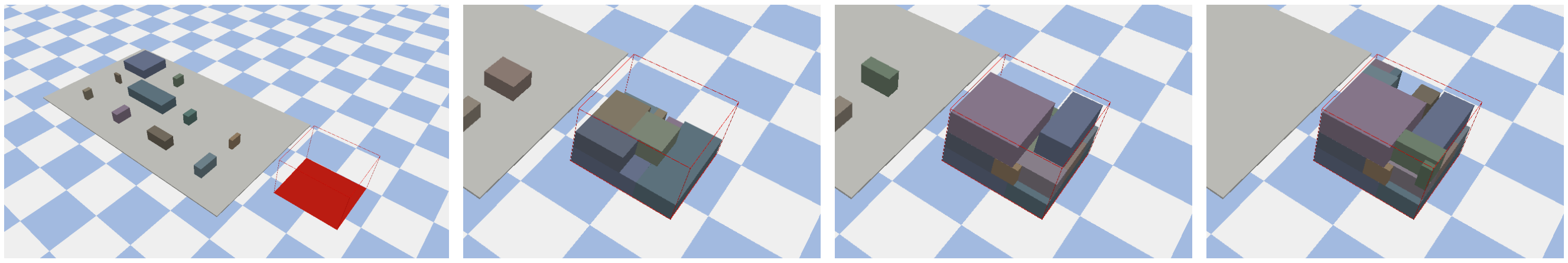

\centering
\newfloatstyle
\small
\setlength{\tabcolsep}{0pt}
\renewcommand{\arraystretch}{1.0}
\newcommand{\packframe}[3]{\includegraphics[trim={#3},clip,width=.229\linewidth]{figures/pl-#1-#2.png}}
\newcommand{\packrow}[8]{%
  \multicolumn{4}{@{}l}{\strut\textbf{#1}\quad #3, #4, #5 and #6 items processed\quad
    #7}\\[1pt]
  \includegraphics[width=.285\linewidth,trim={235bp 160bp 180bp 65bp},clip]{figures/pl-#2-#3.png}
  & \packframe{#2}{#4}{#8} & \packframe{#2}{#5}{#8} & \packframe{#2}{#6}{#8}\\[4pt]}
\begin{tabular*}{\linewidth}{@{\extracolsep{\fill}}cccc@{}}
\toprule
\textbf{Initial tray and bin} & \textbf{Early} & \textbf{Later} & \textbf{Final bin}\\
\midrule
\packrow{Easy 13}{easy-13}{0}{2}{4}{7}{7/7 valid\quad Overall 1.012}{890bp 285bp 110bp 190bp}
\packrow{Easy 3}{easy-3}{0}{2}{5}{8}{7/8 valid\quad Overall 0.961}{890bp 285bp 110bp 190bp}
\packrow{Medium 14}{medium-14}{0}{5}{10}{15}{15/15 valid\quad Overall 1.010}{820bp 250bp 180bp 225bp}
\packrow{Medium 8}{medium-8}{0}{5}{10}{16}{15/16 valid\quad Overall 0.641}{820bp 250bp 180bp 225bp}
\packrow{Hard 13}{hard-13}{0}{7}{14}{21}{21/21 valid\quad Overall 1.003}{775bp 170bp 225bp 305bp}
\packrow{Hard 14}{hard-14}{0}{10}{21}{32}{23/32 valid\quad Overall 0.818}{775bp 170bp 225bp 305bp}
\bottomrule
\end{tabular*}
\caption{PackLab-Bench examples with the VGMP adaptation. Each row follows a single queue
from its initial window through two intermediate states to the settled final state.
The first column shows the tray and bin. The other columns show a fixed crop of the bin for each case. Hard 14 includes six discards
and three height violations. These oblique views are offline renderings of the
recorded actions in the native simulator. The planner received measured geometry.}
\label{fig:packlab-cases}
\end{figure}
\end{addedtext}

\end{document}